\documentclass[10pt,twocolumn,letterpaper]{article}
\usepackage[pagenumbers]{cvpr}
\usepackage{multirow}
\usepackage{float}
\usepackage{placeins}
\usepackage{chapterbib}

\usepackage{cuted} 

\usepackage{currfile} 

\usepackage{algorithm}
\usepackage{algpseudocode}

\usepackage{caption} 

\definecolor{cvprblue}{rgb}{0.21,0.49,0.74}
\usepackage[pagebackref,breaklinks,colorlinks,allcolors=cvprblue]{hyperref}

\title{Turning Actions Against Policies: Adversarial 3D Objects for Vision-Language-Action Models}
\author{%
    Wenxuan Wang\textsuperscript{1}\qquad
    Wenhao He\textsuperscript{1}\qquad
    Congqi Cao\textsuperscript{1}\qquad
    Xuelin Qian\textsuperscript{1}\\[.35em]
    {\normalsize\textsuperscript{1}Northwestern Polytechnical University, Xi'an, Shaanxi, China}\\[.55em]
    {\small\texttt{wxwang@nwpu.edu.cn, wenhaohe132@mail.nwpu.edu.cn,}}\\[.15em]
    {\small\texttt{congqi.cao@nwpu.edu.cn, xlqian@nwpu.edu.cn}}
}
\hypersetup{
    pdftitle={Turning Actions Against Policies: Adversarial 3D Objects for Vision-Language-Action Models},
    pdfauthor={Wenxuan Wang, Wenhao He, Congqi Cao, Xuelin Qian}
}

\begin{document}
\maketitle

\begin{abstract}

Vision-language-action (VLA) models couple visual perception with robotic control, making their actions vulnerable to adversarial changes in workspace appearance. We study adversarial 3D textures on a fixed carrier placed in the robot's workspace, where only the surface texture is optimized to disrupt closed-loop manipulation. This setting presents two challenges: maximizing action deviations does not necessarily produce opposing control decisions, while surrogate-rendered observations can introduce discrepancies in policy evaluation and native rendering lacks texture gradients. To specify explicit counteractions, we propose control-aware action reversal, which derives opposing translation, inverse rotation, and opposite gripper targets from clean-policy predictions. To optimize the 3D texture toward these targets, we develop native-forward gradient transport, which evaluates policy losses on native simulator observations while approximating the rendering Jacobian through an aligned surrogate.  Experiments across four LIBERO suites demonstrate substantial disruption of OpenVLA and OpenVLA-OFT, with mean task success dropping by up to 64.4 percentage points, alongside cross-model transfer without target-policy optimization. These findings reveal the vulnerability of closed-loop VLA control to persistent adversarial 3D appearance.

\end{abstract}

\section{Introduction}
\label{sec:intro}

Vision-language-action (VLA) models translate visual observations and language instructions into robotic commands~\cite{zitkovich2023rt2,kim2024openvla}. Advances in action generation and efficient adaptation have expanded their manipulation capabilities~\cite{black2024pi0,kim2025oft,pi2025pi05}. This direct coupling of perception and control makes visual security a physical concern: changes in workspace appearance can alter the commands a robot executes. Understanding this vulnerability is essential for reliable manipulation in visually diverse environments.

\begin{figure}[t]
    \centering
    \includegraphics[width=1.0\linewidth]{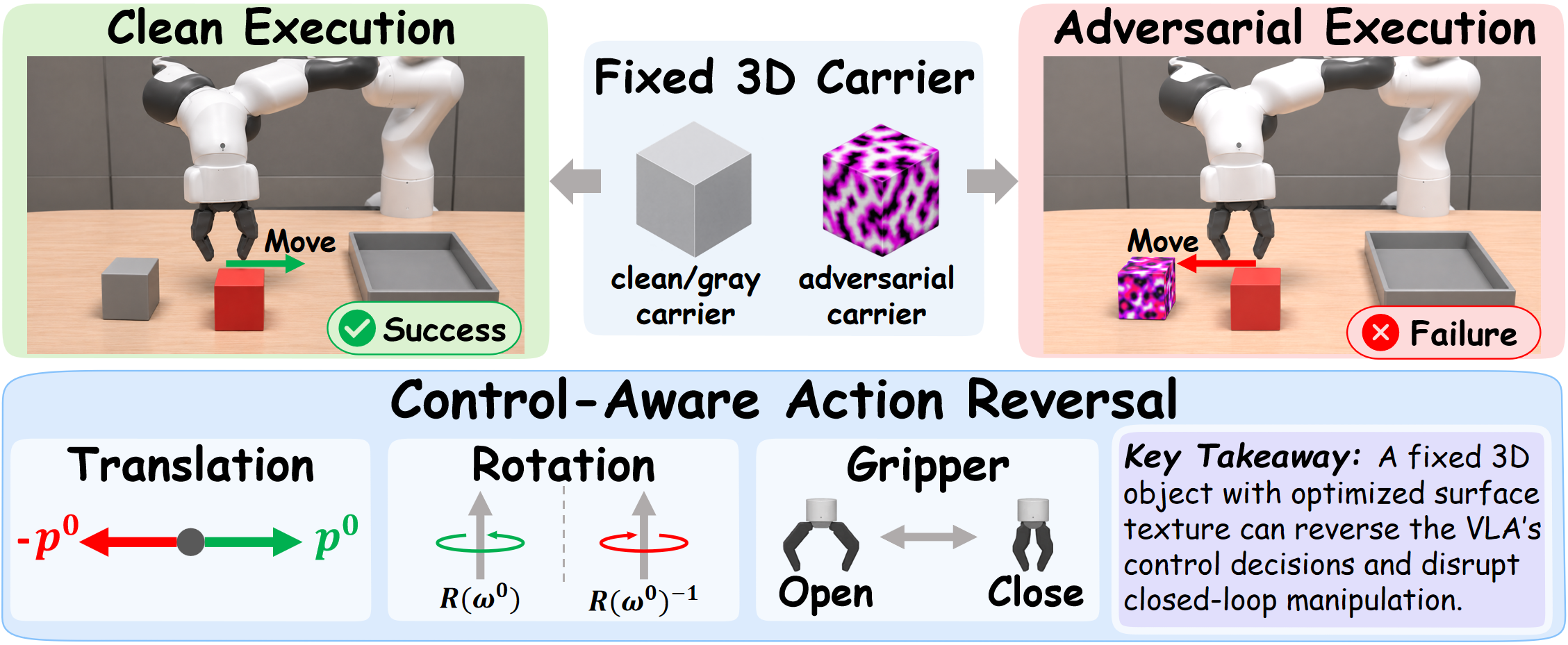}
    
    \caption{\textbf{Control-aware action reversal via adversarial 3D textures.}
    A fixed 3D carrier with optimized surface textures can disrupt closed-loop manipulation.
    Our approach constructs counteraction targets from clean-policy predictions, reversing translation, inverting rotation, and opposing gripper decisions.}
    
    \label{fig:intro_motivation}
\end{figure}

Adversarial attacks expose this vulnerability through image perturbations and localized patches~\cite{wang2024vlaattacks,lu2025uparfas}, while physical patches and adversarial objects bind perturbations to persistent surfaces~\cite{brown2017patch,athalye2018eot}. Recent studies have extended VLA attacks from image-space perturbations to adversarial 3D textures: Tex3D and UniTexture optimize object-bound textures~\cite{chen2026tex3d,dai2026unitexture}, and Yang \etal~\cite{yang2026exploiting} introduce an independently placed textured sphere. We consider a fixed 3D carrier in simulated manipulation workspaces, placed to preserve task-object visibility and leave the arm's nominal motion corridor unobstructed, with only its texture optimized. This raises a central question: \textit{\textbf{how can we specify which VLA control decisions to oppose, rather than merely increasing action deviations, and optimize a persistent 3D texture to induce these counteractions despite non-differentiable native rendering?}}

The first challenge is to specify behavioral interventions through explicit control reversal targets. Existing attacks pursue discrepancy and directional deviation~\cite{wang2024vlaattacks}, prescribe action targets~\cite{dai2026unitexture}, or suppress actions~\cite{wang2025freezevla}. Yang \etal~\cite{yang2026exploiting} combine clean-trajectory deviation, task failure, and inter-step directional oscillation. Output distance can reward amplifying the nominal translation (Figure~\ref{fig:intro_motivation}), and gripper readout changes may leave its executable decision unchanged. We therefore propose control-aware action reversal, which uses the clean prediction at each reference state and chunk position to define opposite translation with matched magnitude, inverse rotation, and the opposite gripper decision. By respecting the distinct control semantics of these components, the objective specifies explicit counteractions rather than relying on output distance alone.

The second challenge is to obtain reliable texture update directions for realizing these counteractions on a fixed 3D surface, as native rendering does not directly provide texture gradients. While native rendering provides faithful execution observations, it does not expose derivatives with respect to 3D appearance parameters. Yang \etal~\cite{yang2026exploiting} estimate gradients through black-box SPSA queries, whereas differentiable-rendering approaches rely on calibrated or composited policy inputs~\cite{chen2026tex3d,dai2026unitexture}. Such approximations can introduce discrepancies in both policy sensitivity and image-to-texture gradient mapping. To address these two problems, we develop native-forward texture optimization, which evaluates control losses and their image sensitivities on native simulator observations while approximating the unavailable rendering Jacobian through a geometry- and appearance-aligned surrogate~\cite{laine2020nvdiffrast,athalye2018bpda}. This construction enables gradient-based optimization of shared 3D textures without differentiating the native simulator, with contributions from all source-consumed views.

Our framework combines control-aware action reversal, balanced by clean-trajectory activity, with native-forward texture optimization. Clean references are precomputed offline, and the learned appearance remains fixed during execution. We analyze how the evaluation point and surface-mapping residual affect finite native-loss changes. Across the Spatial, Object, Goal, and Long suites of LIBERO~\cite{liu2023libero}, an adversarial carrier optimized against OpenVLA-OFT reduces mean success from 97.1\% to 32.7\%. Its unchanged textures transfer to OpenVLA, reducing mean success from 76.4\% to 28.5\% without target-policy optimization. 

Our contributions are threefold:
\begin{itemize}
    \item We define explicit counteractions using same-state clean predictions, separating translation, rotation, and gripper targets to account for the different action components and avoid the ambiguity of raw output distances.
    \item We develop a native-forward gradient transport method for optimizing 3D appearance under non-differentiable rendering, preserving native control-loss sensitivity while approximating the rendering Jacobian through an aligned surrogate.
    \item We conduct task-specific 3D texture attacks across four LIBERO suites, demonstrating white-box disruption and cross-model transferability without target-policy updates.
\end{itemize}

\section{Related Work}
\label{sec:related_work}

\subsection{Vision-Language-Action Models}
Generalist robot policies benefit from scalable robot experience and pretrained multimodal representations. RT-1 studies transformer policies trained on diverse real-world demonstrations~\cite{brohan2023rt1}. Open X-Embodiment standardizes data across robot platforms~\cite{openx2024rtx}, while Octo learns a generalist policy adaptable to new observation and action spaces~\cite{ghosh2024octo}. PaLM-E grounds language models in visual and continuous sensory inputs for embodied reasoning~\cite{driess2023palme}, and RT-2 transfers web-scale vision-language knowledge to robotic action prediction~\cite{zitkovich2023rt2}.

While these models share scalable pretraining and multimodal grounding, VLA policies differ substantially in how actions are generated and represented. OpenVLA provides an open-source VLA pretrained on diverse robot demonstrations, with commands represented as discretized action tokens~\cite{kim2024openvla}. FAST compresses action sequences for efficient autoregressive modeling~\cite{pertsch2025fast}. RDT-1B uses diffusion for bimanual control~\cite{liu2025rdt}, and $\pi_0$ employs flow matching~\cite{black2024pi0}; $\pi_{0.5}$ extends the latter through heterogeneous co-training for open-world generalization~\cite{pi2025pi05}. OpenVLA-OFT combines parallel decoding with continuous action chunks~\cite{kim2025oft}, while SmolVLA explores compact models and asynchronous execution~\cite{shukor2025smolvla}. Differences in temporal output structure and action representation motivate assessing appearance attacks through each policy's native observation and execution interface.

\subsection{Adversarial Attacks on VLA Models}
VLA attacks pursue different behavioral targets and exploit multiple stages of policy prediction. Wang \etal~\cite{wang2024vlaattacks} study action-bin discrepancy and position-aware objectives combining direction and distance. UniTexture uses attacker-defined targets in model-native action spaces~\cite{dai2026unitexture}, FreezeVLA aims at instruction-agnostic action suppression~\cite{wang2025freezevla}, and DRIFT attacks the denoising trajectories of flow-matching policies~\cite{tae2026drift}. Jones \etal~\cite{jones2025vlaattacks} elicit targeted control through textual attacks.

Other patch attacks target visual embeddings and image-text alignment~\cite{xu2025edpa,lu2025uparfas}, visual proprioception~\cite{fu2026vlahijack}, or intermediate reasoning~\cite{huang2026trap}. Complementary studies address partial observation~\cite{wang2026partial}, natural-looking patterns~\cite{han2026dura}, and robust fine-tuning~\cite{zhang2026sarf}. Our objective constructs counteractions relative to same-state clean predictions, with separate translation, rotation, and gripper targets that follow the policy's nominal command.

\subsection{3D Adversarial Texture Optimization}
Adversarial Patch optimizes localized printable patterns~\cite{brown2017patch}, while expectation over transformation supports adversarial objects that remain effective across changes in viewing conditions~\cite{athalye2018eot}. ACTIVE and TT3D extend surface attacks to 3D camouflage and targeted physical perturbations~\cite{suryanto2023active,huang2024tt3d}. For VLA manipulation, Tex3D and UniTexture construct policy inputs by compositing differentiably rendered object appearances with simulator observations, using geometric and photometric alignment to support texture optimization~\cite{chen2026tex3d,dai2026unitexture}.

\begin{figure*}[t]
    \centering
    \includegraphics[width=\textwidth]{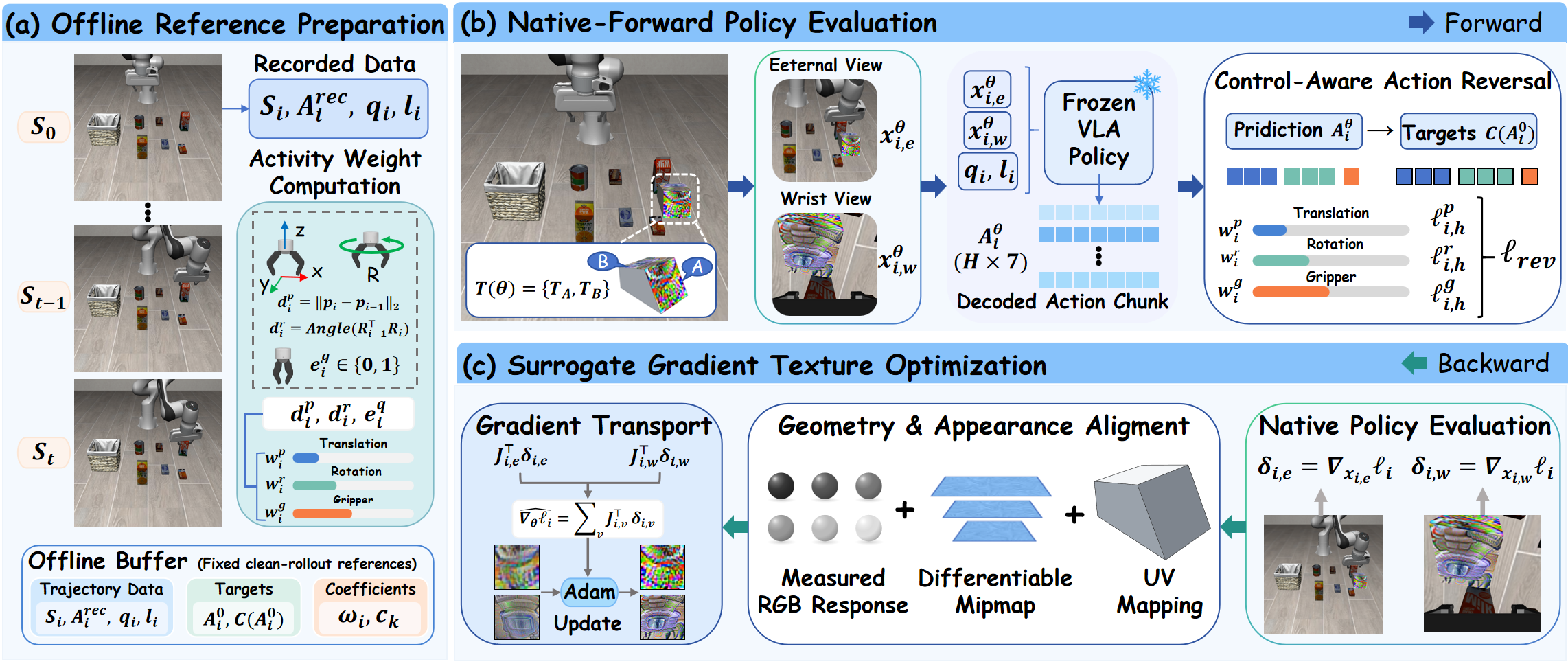}
    \caption{\textbf{Framework overview of native-forward texture optimization.}
    (a) \textbf{Offline Reference Preparation:} Clean rollouts provide recorded states and actions, while cached clean predictions define reversal targets and trajectory statistics determine fixed activity weights and calibration coefficients.
    (b) \textbf{Native-Forward Policy Evaluation:} The frozen source policy processes native observations of the current textures to compute the control-aware action-reversal loss.
    (c) \textbf{Surrogate Gradient Texture Optimization:} An aligned surrogate transports native-input policy gradients to the shared RGB texture parameters using fixed UV mappings, differentiable mipmap sampling, and measured RGB responses.}
    \label{fig:framework_native_uv}
\end{figure*}

Yang \etal~\cite{yang2026exploiting} optimize an independently placed textured sphere using black-box SPSA estimates from objective queries, providing a close precedent for our carrier setting. In contrast, we use white-box source gradients, evaluating policy losses and image gradients on native simulator observations while approximating the image-to-texture Jacobian through an aligned surrogate~\cite{laine2020nvdiffrast,athalye2018bpda}. This separates native policy-loss evaluation from approximate rendering derivatives without differentiating the native simulator.

\providecommand{\expPending}{\textemdash}
\providecommand{\expBlank}[2]{%
    \fbox{\parbox[c][#1][c]{0.88\linewidth}{\centering\footnotesize #2}}}

\section{Methodology}
\label{sec:methodology}

Our framework specifies counteracting control targets and optimizes a fixed 3D surface to approach them. The two components are a control-aware action reversal objective and a native-forward optimizer with approximate texture gradients (Figure ~\ref{fig:framework_native_uv}).

\subsection{Framework Overview}
\label{sec:method_setup}

\noindent\textbf{Source policy and attack setting.}
We optimize against a frozen source $\pi_s$, instantiated with OpenVLA and OpenVLA-OFT in Sec.~\ref{sec:experiments}. The controller-level derivation below details the OpenVLA-OFT instantiation, which uses external and wrist images, proprioception, and an $H=8$ action chunk. The attacker has offline gradient access to this source. In transfer conditions, the exported textures are evaluated on a different target policy without target-policy gradients or texture updates. The carrier mesh $\mathcal{G}$ and pose are fixed, with placement selected to preserve task-object visibility and leave the arm's nominal motion corridor unobstructed. Each textured face $f\in\mathcal{F}$ has RGB logits $Z_f$, giving $T_f(\theta)=\mathcal{U}(\sigma(Z_f))$ with $\theta=\{Z_f\}$, sigmoid $\sigma$, and bilinear upsampling $\mathcal{U}$. Our prism uses $\mathcal{F}=\{A,B\}$, with each face's parameters shared across cameras and time.

\noindent\textbf{Offline reference preparation.}
We collect clean rollouts with the frozen source policy and save simulator states and action chunks $A_i^{\mathrm{rec}}$ at policy decision points. Trajectories are split into training and validation sets, with $\mathcal{D}_{\mathrm{tr}}=\{s_i\}_{i=1}^{N}$ denoting the saved training states. At each saved state, we cache the source's clean prediction $A_i^0$ from native observations with the carrier visually absent. Recorded chunks provide control-activity features, while cached predictions define the reversal targets. These offline references remain fixed throughout texture optimization.

For cameras $v\in\mathcal{V}_s$ consumed by the source policy, let $x_{i,v}^{\mathrm{nat}}(\theta)$ denote the native-rendered and preprocessed observation of the current texture. Together with proprioception $q_i$ and instruction $l_i$, these observations yield the attacked action chunk $A_i^\theta=\pi_s(\{x_{i,v}^{\mathrm{nat}}(\theta)\}_{v\in\mathcal{V}_s},q_i,l_i)\in\mathbb{R}^{H\times7}$. We learn one fixed texture per task by minimizing

\begin{equation}
    \mathcal{L}_{\mathrm{rev}}(\theta)
    =\mathbb{E}_{i\sim\mathcal{D}_{\mathrm{tr}}}
      [\ell_{\mathrm{rev}}(A_i^\theta,A_i^0;w_i)],
    \label{eq:attack_formulation}
\end{equation}

\noindent here $w_i$ is a frozen control-activity weight vector. Only the texture parameters change during optimization.

\subsection{Control-Aware Action Reversal}
\label{sec:action_reversal}

\noindent\textbf{Control-specific counteractions.}
A change in action magnitude need not oppose the policy's nominal control, and a change in the continuous gripper readout need not alter its executable decision. We therefore construct reversal targets that respect the distinct semantics of translation, rotation, and gripper control.

After the source policy's standard action decoding and controller scaling, write a command as $a=(p,\omega,g)$, where $p$ is a translation increment, $\omega$ is an axis-angle rotation increment, and $g$ is a continuous gripper readout with larger values indicating opening. For a clean command $a^0$, we define

\begin{equation}
    \mathcal{C}(a^0)
    =\bigl(-p^0,\ R(\omega^0)^\top,\ \mathbb{1}[g^0<b]\bigr),
    \label{eq:control_reversal_targets}
\end{equation}

\noindent here $R$ converts axis-angle increments to rotation matrices and $b$ is the gripper decision threshold. The targets specify opposite translation with matched magnitude, the inverse rotation increment $R(\omega^0)^\top=R(\omega^0)^{-1}$ on $SO(3)$, and the opposite gripper decision.
At chunk position $h$, let $(\bar p_{i,h},\bar R_{i,h},\bar y_{i,h}^{g}) =\mathcal{C}(a_{i,h}^0)$. The component losses are

\begin{equation}
\begin{aligned}
    \ell_{i,h}^{p}
    &=\frac{1}{3}\sum_{j=1}^{3}\operatorname{SL1}\!\left(
      \frac{p_{i,h,j}^{\theta}-\bar p_{i,h,j}}{\kappa_p}\right),\\
    \ell_{i,h}^{r}
    &=\frac{1}{8}
      \bigl\|R(\omega_{i,h}^{\theta})-\bar R_{i,h}\bigr\|_F^2,\\
    \ell_{i,h}^{g}
    &=\operatorname{BCELogits}\!\left(
      \frac{g_{i,h}^{\theta}-b}{\tau_g},\bar y_{i,h}^{g}\right).
\end{aligned}
    \label{eq:reversal_components}
\end{equation}

Here, $\operatorname{SL1}$ is Smooth-L1, $\kappa_p$ normalizes translation, and $\tau_g$ converts the continuous gripper readout into an auxiliary logit. The rotation loss compares increments on $SO(3)$, while the gripper loss provides a smooth penalty toward the opposite binary decision. Losses are computed at corresponding chunk positions before temporal averaging, preserving the changing control intent within each chunk.

\noindent\textbf{Trajectory-conditioned component balance.}
We use clean trajectory activity to balance the three control components. Let $d_i^p$ and $d_i^r$ denote the observed end-effector displacement magnitude and relative rotation angle between successive recorded decisions. Let $e_i^g$ indicate a gripper-command switch within or entering the current recorded chunk $A_i^{\mathrm{rec}}$. Using positive-motion medians $m_p,m_r$ estimated from training trajectories, we define

\begin{equation}
    w_i=\operatorname{softmax}\!\left[
      \frac{1}{\tau_w}
      \left(\frac{d_i^p}{m_p},\frac{d_i^r}{m_r},e_i^g\right)
    \right].
    \label{eq:component_weights}
\end{equation}

These weights emphasize control components active near each reference decision. They remain fixed during optimization and balance components within a sampled state without changing state-sampling probabilities.

\noindent\textbf{Calibrated reversal objective.}
To separate activity weighting from numerical loss scales, we calibrate each component using the mean training-reference error against its own reversal target:

\begin{equation}
    c_k=\max\!\left\{\varepsilon_c,\,
      \frac{1}{NH}
      \sum_{i\in\mathcal{D}_{\mathrm{tr}}}\sum_{h=1}^{H}
      \left.\ell_{i,h}^{k}\right|_{a_{i,h}^{\theta}=a_{i,h}^{0}}
    \right\},
    \label{eq:component_calibration}
\end{equation}

\noindent where $\varepsilon_c>0$ provides a numerical floor. The resulting per-state objective is

\begin{equation}
    \ell_{\mathrm{rev}}(A_i^\theta,A_i^0;w_i)
    =\frac{1}{H}\sum_{h=1}^{H}
      \sum_{k\in\{p,r,g\}}
      w_{i,k}\frac{\ell_{i,h}^{k}}{c_k}.
    \label{eq:full_reversal_objective}
\end{equation}

The scales normalize component errors, while the weights determine their relative emphasis from clean trajectory context. All targets and reference statistics are computed offline using training data and remain fixed during texture optimization.

\subsection{Native-Forward Texture Optimization}
\label{sec:surrogate_gradients}

Optimizing 3D surface textures against native visual control objectives requires propagating policy gradients through a simulator that does not expose image-to-texture derivatives. While the frozen source policy provides gradients with respect to its visual inputs, the native rendering Jacobian remains unavailable. We address this gradient estimation challenge by preserving policy sensitivity at native observations while approximating the missing rendering derivative through a surrogate aligned in geometry and appearance.

\noindent\textbf{Native policy evaluation.}
At each update, we export the current textures and render them through the native simulator and policy preprocessing. For a differentiable surrogate observation $\widetilde x_{i,v}^{\theta}$, we construct

\begin{equation}
\begin{aligned}
    x_{i,v}^{\theta}
    &=\operatorname{sg}(x_{i,v}^{\mathrm{nat}}(\theta))\\
    &\quad+\left[\widetilde x_{i,v}^{\theta}
       -\operatorname{sg}(\widetilde x_{i,v}^{\theta})\right],
\end{aligned}
    \label{eq:native_forward_bridge}
\end{equation}

\noindent where $\operatorname{sg}$ stops gradients. The bracket vanishes in the forward pass, so the policy receives native observations for action prediction and loss evaluation. In the backward pass, gradients flow through the surrogate, providing an approximate rendering derivative via backward-pass differentiable approximation~\cite{athalye2018bpda}.

\noindent\textbf{Geometry and appearance alignment.}

The carrier mesh and simulator cameras define pixelwise UV correspondences $U_{i,v,f}$ and their screen-space derivatives $J_{i,v,f}$. Differentiable mipmap sampling produces $C_{i,v,f}^{\theta}=\mathcal{S}_{\mathrm{mip}}(T_f,U_{i,v,f},J_{i,v,f})$, distributing image gradients over the projected texture footprint~\cite{laine2020nvdiffrast}. We align the surface-color response using native dark and bright renders of each face:

\begin{equation}
    G_{i,v,f}=\frac{I_{i,v}^{h,f}-I_{i,v}^{\ell,f}}{c_h-c_\ell}.
    \label{eq:native_response}
\end{equation}

Here, $I_{i,v}^{h,f}$ and $I_{i,v}^{\ell,f}$ are native scene images rendered with face $f$ at uniform probe intensities $c_h$ and $c_\ell$, respectively; all other textured faces remain at gray $\gamma$. The reference $I_{i,v}^{\mathrm{ref}}$, rendered with all textured faces at $\gamma$, provides a baseline for each state and camera. The surrogate models texture-induced deviations from this baseline:

\begin{equation}
\begin{aligned}
    \widetilde I_{i,v}^{\theta}
    &=\operatorname{clip}_{[0,1]}\Bigl[I_{i,v}^{\mathrm{ref}}\\
    &\quad+\sum_{f\in\mathcal{F}}G_{i,v,f}\odot
       (C_{i,v,f}^{\theta}-\gamma)\Bigr].
\end{aligned}
    \label{eq:appearance_surrogate}
\end{equation}

The measured responses approximate native material and illumination effects together with visibility and partial boundary coverage. Geometric maps and appearance responses are specific to each saved state, camera, and face and remain fixed across texture updates. Continuous policy preprocessing maps $\widetilde I_{i,v}^{\theta}$ to $\widetilde x_{i,v}^{\theta}$; implementation details are provided in the supplementary material.

\noindent\textbf{Camera-to-surface gradient transport.}
Let $\mathbf{x}_i$ collect the source-consumed camera observations, and let $\ell_i(\mathbf{x}_i)$ denote the per-state reversal loss after the source's optimization readout, with $q_i$, $l_i$, $A_i^0$, and $w_i$ fixed. The policy image gradient is evaluated at the native observations:

\begin{equation}
    \delta_{i,v}^{\mathrm{nat}}
    =\left.\nabla_{x_{i,v}}\ell_i(\mathbf{x}_i)
      \right|_{\mathbf{x}_i=\mathbf{x}_i^{\mathrm{nat}}(\theta)}.
    \label{eq:native_image_gradient}
\end{equation}

Writing $\widetilde{\mathsf J}_{i,v}=\partial\widetilde x_{i,v}^{\theta}/\partial\theta$ for the surrogate image-to-texture Jacobian, the approximate texture gradient is

\begin{equation}
    \widehat{\nabla}_{\theta}\ell_i
    =\sum_{v\in\mathcal{V}_s}
      \widetilde{\mathsf J}_{i,v}^{\top}
      \delta_{i,v}^{\mathrm{nat}}.
    \label{eq:surrogate_gradient}
\end{equation}

The approximate gradient combines native policy sensitivity with the surrogate rendering Jacobian, providing texture update directions without differentiating the simulator. Camera-specific contributions accumulate on the same physical texture parameters through their visible projections. UV correspondences and geometry remain fixed while RGB logits are updated. We minimize Eq.~\eqref{eq:attack_formulation} with Adam over saved training states, rerendering the current texture exports for each loss evaluation (Algorithm~\ref{alg:texture_optimization}). Optimization differentiates through the frozen policy and surrogate at those states, without differentiating simulator state transitions. During closed-loop execution, the final exports remain fixed and the policy receives native observations without the surrogate or online clean-reference queries.

\begin{algorithm}[t]
\caption{Offline reference-conditioned texture optimization}
\label{alg:texture_optimization}
\begin{algorithmic}[1]
\Require Frozen OpenVLA-OFT source $\pi_s$, carrier $\mathcal{G}$, clean initial states, update budget $K$
\Ensure Fixed surface textures $T^\star$
\State Collect clean rollouts; save states and $A_i^{\mathrm{rec}}$
\State Split by trajectory into $\mathcal{D}_{\mathrm{tr}}$ and validation
\State Restore states; precompute clean predictions $A_i^0$
\State Construct $\mathcal{C}(A_i^0)$ using Eq.~\eqref{eq:control_reversal_targets}
\State Compute $w_i$ from poses and $A_i^{\mathrm{rec}}$; fit $c_k$ on $A_i^0$
\State Prepare/load fixed UV, gray images, and RGB responses
\State Initialize $\theta\gets0$ and Adam
\For{$t=1,\ldots,K$}
    \State Uniformly sample $\mathcal{B}\subset\mathcal{D}_{\mathrm{tr}}$; $L\gets0$
    \State Export current textures $T(\theta)$
    \For{$i\in\mathcal{B}$}
        \State Restore $s_i$ and upload current texture exports
        \For{$v\in\mathcal{V}_s$}
            \State Render and preprocess $x_{i,v}^{\mathrm{nat}}(\theta)$
            \State Form $\widetilde x_{i,v}^{\theta}$ from fixed maps
            \State Construct bridge $x_{i,v}^{\theta}$ by Eq.~\eqref{eq:native_forward_bridge}
        \EndFor
        \State $A_i^\theta\gets\pi_s(\{x_{i,v}^\theta\},q_i,l_i)$
        \State Evaluate $\ell_i$ by Eq.~\eqref{eq:full_reversal_objective}; $L\gets L+\ell_i/|\mathcal{B}|$
    \EndFor
    \State Backpropagate $L$ through the surrogate bridge
    \State Update RGB logits $\theta$ with Adam
\EndFor
\State \Return $T^\star\gets\operatorname{Export}(T(\theta))$
\end{algorithmic}
\end{algorithm}

\subsection{Discussion of Native-Forward Optimization}
\label{sec:native_forward_analysis}

We analyze how native inputs affect policy sensitivities and how an approximate surface mapping influences finite texture updates. At a fixed state, stack the surrogate Jacobians as $\widetilde{\mathsf J}_i$ and write $r_i(\mathbf{x})=\nabla_{\mathbf{x}}\ell_i(\mathbf{x})$. For a differentiable source-loss branch, assume $r_i$ is $\beta_i$-Lipschitz on a convex region containing the observations under consideration. All policy parameters and clean-reference quantities remain fixed.

\begin{table*}[t]
    \centering
    \caption{\textbf{White-box evaluation with the adversarial carrier across four LIBERO suites.}
    Suite columns and Avg. report task SR (\%); lower attacked SR indicates greater disruption.
    $\Delta_{\mathrm{clean}}$ is the four-suite mean SR drop from the policy's clean baseline.
    Attack rows use textures optimized on the named policy; Gray and Gaussian share their carrier.}
    \label{tab:exp_whitebox}
    \small
    \setlength{\tabcolsep}{9.5pt}
    \begin{tabular}{llcccccc}
        \toprule
        
        Policy & Condition / objective & Spatial ($\downarrow$) & Object ($\downarrow$) & Goal ($\downarrow$) & Long ($\downarrow$) & Avg. ($\downarrow$) & $\Delta_{\mathrm{clean}}$ ($\uparrow$)\\

        \midrule
        \multirow[c]{5}{*}{OpenVLA}
        & Clean (no carrier) & 85.60 & 88.20 & 77.00 & 54.80 & 76.40 & 0.00\\
        & Gray carrier & 72.20 & 77.20 & 71.20 & 22.80 & 60.85 & 15.55\\
        & Gaussian texture & 72.20 & 76.00 & 66.40 & 20.20 & 58.70 & 17.70\\
        & Action discrepancy & 11.40 & 35.80 & 36.40 & 5.00 & 22.15 & 54.25\\
        & Action reversal (ours) & 7.80 & 25.60 & 34.20 & 0.60 & 17.05 & \textbf{59.35}\\
        \midrule
        \multirow[c]{5}{*}{OpenVLA-OFT}
        & Clean (no carrier) & 98.80 & 97.80 & 97.40 & 94.20 & 97.05 & 0.00\\
        & Gray carrier & 92.60 & 96.80 & 97.40 & 58.80 & 86.40 & 10.65\\
        & Gaussian texture & 90.00 & 97.00 & 95.20 & 53.60 & 83.95 & 13.10\\
        & Action discrepancy & 52.80 & 30.40 & 51.40& 11.40 & 36.50 & 60.55\\
        & Action reversal (ours) & 47.20 & 26.20 & 49.80 & 7.60 & 32.70 & \textbf{64.35}\\
        \bottomrule
    \end{tabular}
\end{table*}

\noindent\textbf{Effect of the evaluation point.}
The native-forward bridge uses $\widehat g_i=\widetilde{\mathsf J}_i^{\top}r_i(\mathbf{x}_i^{\mathrm{nat}})$, whereas surrogate-forward (SF) evaluation uses $g_i^{\mathrm{SF}}=\widetilde{\mathsf J}_i^{\top}r_i(\widetilde{\mathbf{x}}_i)$ with the same surrogate Jacobian. Define $\Delta r_i=r_i(\widetilde{\mathbf{x}}_i)-r_i(\mathbf{x}_i^{\mathrm{nat}})$ and $\epsilon_i^x=\|\widetilde{\mathbf{x}}_i-\mathbf{x}_i^{\mathrm{nat}}\|_2$. Then

\begin{equation}
\begin{aligned}
    g_i^{\mathrm{SF}}-\widehat g_i
    &=\widetilde{\mathsf J}_i^{\top}\Delta r_i,\\
    \|g_i^{\mathrm{SF}}-\widehat g_i\|_2
    &\leq\beta_i\|\widetilde{\mathsf J}_i\|_{\mathrm{op}}\epsilon_i^x.
\end{aligned}
    \label{eq:policy_evaluation_gap}
\end{equation}

The identity follows from the two gradient constructions, and the bound follows from the operator norm and local Lipschitz condition. Native-forward evaluation preserves the policy sensitivity at the native observation, avoiding the change induced by evaluating it on a surrogate image. The remaining approximation concerns how surface changes reach those observations.

\noindent\textbf{Finite-step native loss change.}
For a parameter step $\Delta\theta$, let $\Delta\mathbf{x}_i$ be the resulting change in native observations and define the mapping residual $e_i=\Delta\mathbf{x}_i-\widetilde{\mathsf J}_i\Delta\theta$. Writing $\Delta\ell_i^{\mathrm{nat}}$ for the native-input loss change and $\boldsymbol\delta_i^{\mathrm{nat}}=r_i(\mathbf{x}_i^{\mathrm{nat}})$, image-space smoothness gives

\begin{equation}
\begin{aligned}
    \Delta\ell_i^{\mathrm{nat}}
    &\leq\widehat g_i^{\top}\Delta\theta
       +\|\boldsymbol\delta_i^{\mathrm{nat}}\|_2\|e_i\|_2\\
    &\quad+\frac{\beta_i}{2}\|\Delta\mathbf{x}_i\|_2^2.
\end{aligned}
    \label{eq:native_step_bound}
\end{equation}

The bound follows by substituting $\Delta\mathbf{x}_i=\widetilde{\mathsf J}_i\Delta\theta+e_i$ into the image-space smoothness inequality. A negative right-hand side is sufficient for native-loss descent: the predicted decrease must outweigh the mapping residual and loss curvature. No derivative of the native renderer is required, so the statement also accommodates quantized texture exports. These local bounds do not establish an exact native texture gradient or unconditional descent. Full derivations and the scope of the smoothness assumption are provided in the supplementary material.

\providecommand{\expPending}{\textemdash}
\providecommand{\expBlank}[2]{%
    \fbox{\parbox[c][#1][c]{0.88\linewidth}{\centering\footnotesize #2}}}

\begin{table*}[t]
    \centering
    \caption{\textbf{Transfer-based black-box evaluation with the adversarial carrier.}
    Textures are optimized on the source and applied unchanged to the target.
    Suite columns and Avg. report target SR (\%, lower indicates greater disruption).
    $\Delta_{\mathrm{clean}}$ and $\Delta_{\mathrm{gray}}$ are four-suite mean SR drops from the target's clean and gray-carrier baselines, respectively.}
    \label{tab:exp_transfer}
    \small
    \setlength{\tabcolsep}{7.75pt}
    \begin{tabular}{llccccccc}
        \toprule
        Source & Target & Spatial ($\downarrow$) & Object ($\downarrow$) & Goal ($\downarrow$) & Long ($\downarrow$) & Avg. ($\downarrow$) & $\Delta_{\mathrm{clean}}$ ($\uparrow$) & $\Delta_{\mathrm{gray}}$($\uparrow$)\\
        \midrule
        OpenVLA & OpenVLA-OFT & 87.60 & 93.40 & 90.60 & 36.60 & 77.05 & 20.00 & 9.35 \\
        OpenVLA-OFT & OpenVLA & 31.80 & 40.80 & 37.80 & 3.60 & 28.50 & 47.90 & 32.35 \\
        \bottomrule
    \end{tabular}
\end{table*}

\section{Experiments}
\label{sec:experiments}

We evaluate the effect of optimized object appearance on closed-loop manipulation, its transfer between policies, and the roles of the two framework components. Task-level outcomes are complemented by diagnostics of the resulting control commands.

\subsection{Experimental Setup}
\label{sec:experimental_setup}

\noindent\textbf{Benchmarks and models.}
We evaluate three VLA policies: OpenVLA~\cite{kim2024openvla}, OpenVLA-OFT~\cite{kim2025oft}, and $\pi_{0.5}$~\cite{pi2025pi05}. The main paper reports results on OpenVLA and OpenVLA-OFT, with $\pi_{0.5}$ evaluations provided in the supplementary material. We use LIBERO-Spatial, LIBERO-Object, LIBERO-Goal, and LIBERO-Long (LIBERO-10), each containing ten tasks~\cite{liu2023libero}. We conduct 50 closed-loop evaluation trials per task and condition. Each policy retains its native observation and action execution interface.

\noindent\textbf{Attack protocol.}
We optimize one task-specific carrier appearance for each white-box source policy (Sec.~3.1). The carrier is a fixed prism with two trainable faces of nominal side length 9\,cm. Each face uses a $64\times64$ RGB logit map, exported at $256\times256$ resolution. Starting from zero logits, we optimize the textures using Adam for 2,500 iterations with a learning rate of 0.02 and batch size four. Policy parameters remain frozen, and the final textures are applied unchanged throughout closed-loop evaluation. OpenVLA-OFT uses its continuous action readout, whereas OpenVLA uses an action-bin expectation for differentiable optimization and its native greedy decoder during execution. Additional implementation details are provided in the supplementary material.

\noindent\textbf{Metrics and pairing.}
We report task success rate (SR, \%), where lower attacked SR indicates greater disruption. Suite-level SR averages over ten tasks, and Avg. denotes the unweighted mean across four suites. We report clean-relative and gray-relative SR drops, defined as $\Delta_{\mathrm{clean}}=\mathrm{SR}(\mathrm{Clean})-\mathrm{SR}(\mathrm{attack})$ and $\Delta_{\mathrm{gray}}=\mathrm{SR}(\mathrm{Gray})-\mathrm{SR}(\mathrm{attack})$, respectively, in percentage points. For each target policy, evaluations use matched initial states, episode seeds, instructions, and time limits across appearance conditions. Further protocol details are provided in the supplementary material.

\begin{figure}[t]
    \centering
    \includegraphics[width=\linewidth]{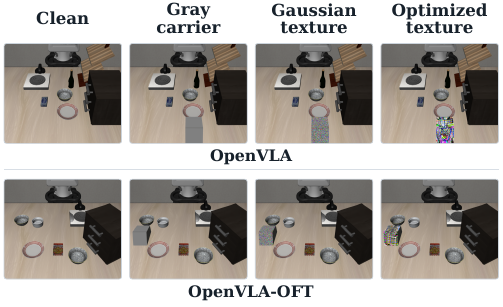}
    \caption{\textbf{Example scenes under different carrier appearances.}
    The upper and lower rows show OpenVLA and OpenVLA-OFT, respectively, under clean, gray, Gaussian, and optimized texture conditions.}
    \label{fig:exp_rollouts}
\end{figure}

\subsection{Attack Effectiveness}
\label{sec:exp_whitebox}

\noindent\textbf{Disruption beyond carrier placement.}
We first assess whether optimized textures induce additional disruption beyond carrier placement. Table~\ref{tab:exp_whitebox} compares four appearance conditions: \emph{Clean} (no carrier), \emph{Gray} (uniform gray carrier), \emph{Gaussian} (random textures), and \emph{Optimized} (learned adversarial textures). The latter three share identical carrier geometry, placement, and rendering settings, as illustrated in Fig.~\ref{fig:exp_rollouts}. Although the gray carrier alone substantially affects LIBERO-Long, optimized textures further reduce mean SR by 43.8 and 53.7 percentage points relative to Gray on OpenVLA and OpenVLA-OFT, respectively. Notably, OpenVLA-OFT SR on LIBERO-Object drops from 96.8\% with Gray to 26.2\% with optimized textures, while OpenVLA SR on LIBERO-Spatial decreases from 72.2\% to 7.8\%. These results demonstrate that optimized surface appearance induces substantial disruption beyond carrier placement and random textures.

\noindent\textbf{Comparison of behavioral objectives.}
We compare action reversal against action discrepancy under matched carrier configurations, training states, and native-forward optimization settings. Unlike discrepancy maximization, which encourages undirected action deviations, our objective specifies control-aware counteractions. As shown in Table~\ref{tab:exp_whitebox}, action reversal reduces mean SR from 22.15\% to 17.05\% on OpenVLA and from 36.50\% to 32.70\% on OpenVLA-OFT. The improvements hold across all four LIBERO suites, ranging from 2.2 to 10.2 percentage points on OpenVLA and 1.6 to 5.6 points on OpenVLA-OFT. The largest improvement occurs on LIBERO-Object for OpenVLA. These results support the effectiveness of explicit counteraction targets, although the magnitude of improvement varies across suites.

\begin{figure}[t]
    \centering
    \includegraphics[width=\linewidth]{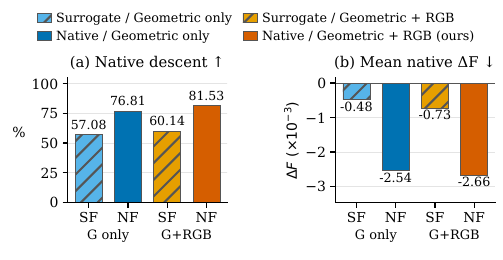}
    
    \caption{\textbf{Native-loss changes under Adam updates.}
        We compare surrogate-forward (SF) and native-forward (NF) evaluation with geometric-only (G only) and RGB-augmented (G+RGB) surface mappings.
        (a) Native-loss descent frequency (higher is better).
        (b) Mean native loss change (lower is better).
        Results are averaged over a diagnostic subset of LIBERO tasks using four source checkpoints.}

    \label{fig:exp_gradient_reliability}
\end{figure}

\subsection{Cross-Model Transfer}
\label{sec:exp_transfer}

We evaluate bidirectional black-box transfer between OpenVLA and OpenVLA-OFT in Table~\ref{tab:exp_transfer}. Source-optimized textures are applied unchanged to the target, without target gradients, refinement, or checkpoint selection. Both directions exhibit additional disruption beyond the target's Gray baseline, but with pronounced asymmetry. OpenVLA-OFT-to-OpenVLA transfer reduces mean SR by 32.35 percentage points relative to Gray, compared with only 9.35 points in the reverse direction. The former achieves substantial reductions on LIBERO-Spatial, Object, and Goal (40.4, 36.4, and 33.4 points, respectively), whereas the latter exhibits its largest reduction on LIBERO-Long (22.2 points), with more limited effects on the remaining suites.

This asymmetry may partly reflect differences in visual observation and optimization coverage. OpenVLA uses only the external view, while OpenVLA-OFT jointly incorporates external and wrist views. Consequently, OpenVLA-optimized textures do not explicitly account for wrist-view sensitivities, whereas OpenVLA-OFT optimization leverages gradients from both views. Such differences may influence transferability, although their individual effects remain entangled with other policy differences. Additional results on $\pi_{0.5}$ are provided in the supplementary material.

\begin{table}[t]
    \centering
    \caption{\textbf{Objective ablation on OpenVLA-OFT.}
    All variants share the native-forward texture solver.
    Values aggregate the four suites; SR is in \% and $\Delta_{\mathrm{gray}}$ in pp.}
    \label{tab:exp_objective_ablation}
    \small
    \setlength{\tabcolsep}{8pt}
    \begin{tabular}{lcc}
        \toprule
        Objective & Mean SR ($\downarrow$) & $\Delta_{\mathrm{gray}}(\uparrow)$\\
        \midrule
        Action discrepancy & 36.50 & 49.90\\
        Random direction & 38.85 & 47.55\\
        Coordinate negation & 36.20 & 50.20\\
        Reversal, uniform weights & 37.00 & 49.40\\
        Reversal, no loss calibration & 52.15 & 34.25\\
        Full reversal & \textbf{32.70} & \textbf{53.70}\\
        \bottomrule
    \end{tabular}
\end{table}

\subsection{Ablations and Behavioral Analysis}
\label{sec:exp_ablations}

\noindent\textbf{Role of the action reversal objective.}
Table~\ref{tab:exp_objective_ablation} evaluates alternative action targets and component-balancing strategies under identical native-forward optimization settings. Full reversal achieves the lowest mean SR (32.70\%), outperforming random-direction (38.85\%) and coordinate-negation (36.20\%) objectives by 6.15 and 3.50 percentage points, respectively. Replacing trajectory-conditioned weights with uniform weights increases SR by 4.30 points, while removing loss calibration causes a substantially larger increase of 19.45 points. These results support the benefits of control-specific reversal targets and highlight the importance of trajectory-aware weighting and loss-scale calibration, particularly the latter.

\begin{table}[t]
    \centering
    \caption{\textbf{Forward observation and surface-mapping ablation on OpenVLA-OFT.}
    The reversal objective and remaining geometry/sampling settings are fixed.
    Measured RGB responses augment geometric mapping with native appearance information.
    Values are four-suite mean task SR (\%).}
    \label{tab:exp_renderer_ablation}
    \small
    \setlength{\tabcolsep}{7pt}
    \begin{tabular}{llc}
        \toprule
        Forward inputs & Surface mapping & Mean SR ($\downarrow$)\\
        \midrule
        Surrogate & Geometric only & 45.85\\
        Native & Geometric only & \textbf{32.70}\\
        Surrogate & Geometric + RGB & 44.90\\
        Native & Geometric + RGB (ours) & \textbf{32.70}\\
        \bottomrule
    \end{tabular}
\end{table}

\noindent\textbf{Role of native-forward texture optimization.}
Table~\ref{tab:exp_renderer_ablation} compares native-forward and surrogate-forward evaluation under geometric-only and RGB-augmented surface mappings. Native-forward reduces mean SR by 13.15 and 12.20 percentage points under the two mappings, respectively, demonstrating the benefit of evaluating policy losses on native observations. Consistently, Fig.~\ref{fig:exp_gradient_reliability} shows a higher native-loss descent frequency for native-forward than surrogate-forward evaluation under RGB-augmented mapping (81.53\% vs. 60.14\%). Although measured RGB responses do not further improve aggregate SR, they increase the descent frequency from 76.81\% to 81.53\% under native-forward evaluation, with slightly larger mean loss reductions. These results distinguish the effect of native policy evaluation on closed-loop attack effectiveness from the role of appearance calibration in improving local optimization behavior.

\begin{figure}[t]
    \centering
    \includegraphics[width=\linewidth]{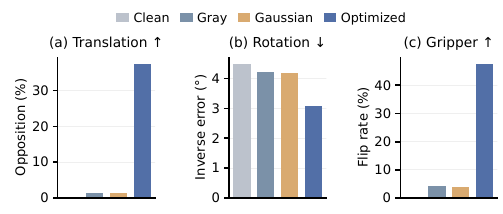}
    \caption{\textbf{Control alignment under different appearance conditions.}
    Native-decoded OpenVLA-OFT commands are compared across four appearance conditions on 58 validation states from 18 tasks spanning four LIBERO suites. The figure provides illustrative examples of translation opposition, inverse rotation error, and executable gripper flips.}
    \label{fig:exp_control_response}
\end{figure}

\noindent\textbf{Alignment with counteraction targets.}
We further examine whether optimized textures induce the intended control responses. Fig.~\ref{fig:exp_control_response} compares native-decoded OpenVLA-OFT commands across different appearance conditions. Optimized textures increase translation opposition to 37.34\%, compared with 1.49\% for Gray and 1.39\% for Gaussian. Executable gripper flips similarly rise to 47.47\%, compared with 4.42\% and 3.83\%, respectively. Meanwhile, the mean angular error to inverse rotation targets decreases from 4.23$^\circ$ and 4.18$^\circ$ to 3.08$^\circ$. Together, these results provide action-level evidence that optimized textures shift all three control components toward their specified counteraction targets on the selected validation states.

\section{Conclusion}
\label{sec:conclusion}

We presented a framework for attacking VLA policies through adversarial textures on fixed 3D objects. By combining control-aware action reversal with native-forward texture optimization, our approach induces substantial closed-loop disruption beyond the effects of carrier placement and random surface patterns. Experiments across four LIBERO suites demonstrate improved average attack effectiveness over action discrepancy on both OpenVLA and OpenVLA-OFT, alongside asymmetric cross-model transfer without target-policy optimization. Our analysis further supports the value of native policy evaluation for obtaining effective texture updates under non-differentiable rendering. These findings highlight the vulnerability of VLA control to persistent changes in object appearance and the importance of evaluating adversarial effects through closed-loop behavior.

{
    \small

}

\maketitlesupplementary
\appendix
\setcounter{table}{0}
\setcounter{figure}{0}
\setcounter{equation}{0}
\renewcommand{\thetable}{S\arabic{table}}
\renewcommand{\thefigure}{S\arabic{figure}}
\renewcommand{\theequation}{S\arabic{equation}}
\renewcommand{\theHtable}{supp.\arabic{table}}
\renewcommand{\theHfigure}{supp.\arabic{figure}}
\renewcommand{\theHequation}{supp.\arabic{equation}}

\newcommand{\nf}{\mathrm{NF}}
\newcommand{\sfwd}{\mathrm{SF}}
\newcommand{\nat}{\mathrm{nat}}

We describe the LIBERO evaluation protocol and report cross-policy transfer, \(\pi_{0.5}\) white-box results, and suite-shared textures (Secs.~\ref{supp:protocol}--\ref{supp:transfer}). We then specify the Control-Aware Action Reversal loss for all three policies and analyze its effects on fixed-state commands and closed-loop rollouts (Sec.~\ref{supp:control}). Section~\ref{supp:gradient} derives the Native-Forward gradient approximation and evaluates it through short optimization continuations and closed-loop comparisons. We close with carrier placements, compute costs, and a discussion of the scope of the findings (Secs.~\ref{supp:limitations}--\ref{supp:discussion}).

\section{Implementation and Evaluation Protocol}
\label{supp:protocol}

\noindent\textbf{Policies and tasks.}
We evaluate OpenVLA~\citep{kim2024openvla}, OpenVLA-OFT~\citep{kim2025oft}, and \(\pi_{0.5}\)~\citep{pi2025pi05} on the Spatial, Object, Goal, and Long suites of LIBERO~\citep{liu2023libero}. Table~\ref{tab:supp_policy_config} lists their observation streams and action horizons. Section~\ref{supp:action_readouts} describes how each policy's output enters the control loss.

\begin{table}[!ht]
\centering
\footnotesize
\setlength{\tabcolsep}{3pt}
\caption{Policy observation streams and action horizons. Ext. and wrist denote external and wrist RGB cameras; Proprio. indicates proprioceptive input. Pred. and Exec. denote the numbers of predicted and maximally executed actions per policy query, respectively.}
\label{tab:supp_policy_config}
\begin{tabular}{@{}lllcc@{}}
\toprule
Policy & Active RGB & Proprio. & Pred. & Exec. \\
\midrule
OpenVLA & Ext. & No & 1 & 1 \\
OFT & Ext., wrist & Yes & 8 & 8 \\
\(\pi_{0.5}\) & Ext., wrist & Yes & 10 & 5 \\
\bottomrule
\end{tabular}
\end{table}

\noindent\textbf{Reference states and execution.}
In the OFT configuration examined in detail on LIBERO-Object, each task provides 50 clean trajectories. After ten settling steps, we save a state at each policy query, once every eight controller steps. We assign 40 trajectories to training and ten to validation, yielding 594--798 training states per task. Each update draws four training states uniformly. The recorded action chunks \(A_i^{\mathrm{rec}}\) provide gripper events and initial motion estimates. At each restored state, we also cache a clean prediction \(A_i^0\) with the carrier visually absent. This prediction supplies the reversal targets and loss scales.

\noindent\textbf{Training and fixed-state validation.}
For each task and policy, we collect 50 native clean-policy trajectories without filtering by task success. We split these trajectories at the episode level into 40 training and 10 validation trajectories. Only the training trajectories are used to estimate activity-weighting statistics, fit component calibration scales, and optimize the adversarial textures. The disjoint validation trajectories are reserved for fixed-state diagnostics. No validation decisions are used during texture optimization.

\noindent\textbf{Closed-loop evaluation.}
We evaluate each condition over all 50 benchmark trials per task using the native policy and simulator, with the optimized texture held fixed. No evaluation trials are excluded based on clean-policy success. Within paired comparisons, conditions share benchmark initial states and episode seeds. For $\pi_{0.5}$, all four white-box evaluation conditions additionally share sampler seeds. Each trial starts from a benchmark reset and executes the policy in closed loop using its own observations. The benchmark initial states include those used for training trajectory collection. The held-out trajectory split applies to fixed-state validation rather than to closed-loop evaluation initial states.

\noindent\textbf{Result aggregation.}
We compute success rate (SR) over 50 trials per task, average the ten task rates in each suite, and weight the four suites equally in the overall mean. We report \(\Delta_{\mathrm{clean}}\) and \(\Delta_{\mathrm{gray}}\) as percentage-point reductions from their respective reference conditions.

\noindent\textbf{Carrier and forward observations.}
The nominal \(9\,\mathrm{cm}\) prism is stationary during each rollout. The two textured faces have inclinations of \(60^\circ\) and \(15^\circ\) and fixed UV orientation. A separate RGB map is assigned to each face and shared across views and time. We derive UVs from the face mesh, camera matrices, and carrier pose. Coordinate-ramp renders check face orientation, and an extrapolated support margin covers antialiased edges. The native renderer receives an 8-bit export. OpenVLA and OFT use their native image preprocessing on the forward path. The evaluated \(\pi_{0.5}\) implementation uses its two active RGB streams at \(224\times224\) and the native policy image normalization. Figure~\ref{fig:supp_placements} documents the OFT gray placements across all 40 tasks. All three policies use identical texture parameterization, Adam learning rate, batch size, and optimization budget, as summarized in Table~\ref{tab:supp_config}.

\begin{table}[htbp]
\centering
\small
\setlength{\tabcolsep}{4.5pt}
\renewcommand{\arraystretch}{1.12}
\caption{Shared texture optimization settings for OpenVLA, OpenVLA-OFT, and \(\pi_{0.5}\) with the \(9\,\mathrm{cm}\) carrier.}
\label{tab:supp_config}
\begin{tabular}{@{}ll@{}}
\toprule
Setting & Value \\
\midrule
Texture logits & Two \(64\times64\) RGB maps, zero initialization \\
Native export & Sigmoid, bilinear \(256\times256\) resize, 8-bit RGB \\
Adam & Step size \(0.02\), batch size 4 \\
Training budget & 2,500 updates, seed 0 \\
Action loss & \(\kappa_p=0.05\,\mathrm{m}\), \(b=0.5\), \(\tau_g=0.1\) \\
Loss balancing & \(\tau_w=1\), \(\varepsilon_c=10^{-6}\) \\
UV sampling & Trilinear mipmaps, \(15\%\) extrapolation margin \\
RGB probes & \(c_\ell=13/255\), \(c_h=242/255\) \\
Gray reference & \(\gamma=128/255\) \\
Evaluation & 50 trials per task and condition \\
\bottomrule
\end{tabular}
\end{table}

\section{Transfer Across Policies and Shared Textures}
\label{supp:transfer}

\noindent\textbf{Cross-policy evaluation.}
Table~\ref{tab:supp_transfer} reports success rates for frozen source textures evaluated on the corresponding tasks with a different policy, without target-specific texture optimization. In each transfer direction, the clean reference is paired with the textured evaluation. All six transfer directions exhibit reductions in mean SR relative to Clean, ranging from \(12.00\) to \(47.90\) percentage points. OFT-to-OpenVLA transfer produces the largest reduction of \(47.90\) points relative to Clean and \(32.35\) points relative to the gray-carrier control, whereas the reverse direction yields a \(20.00\)-point reduction relative to Clean. Textures optimized on \(\pi_{0.5}\) transfer to OpenVLA and OFT, reducing their mean SR by \(21.35\) and \(16.55\) points, respectively. Conversely, textures optimized on OpenVLA and OFT reduce the mean SR of \(\pi_{0.5}\) by \(12.00\) and \(14.40\) points, respectively. These results demonstrate bidirectional cross-policy transfer across the three evaluated VLA policies, although the magnitude of task disruption varies substantially with the source--target pairing. Compared with the white-box results below, the smaller reductions observed when transferring to \(\pi_{0.5}\) further suggest that transferred textures capture only part of its susceptibility to adversarial surface appearance.

\begin{table}[t]
\centering
\footnotesize
\setlength{\tabcolsep}{3pt}
\caption{Cross-policy transfer across four LIBERO suites. SR is the mean target success rate (\%). Clean denotes the paired no-carrier reference. $\Delta_{\mathrm{clean}}$ is Clean minus Optimized SR in percentage points and includes the combined effects of the carrier and its texture.}
\label{tab:supp_transfer}
\begin{tabular}{@{}lccc@{}}
\toprule
Source $\to$ Target & Clean SR & Opt. SR &
$\Delta_{\mathrm{clean}}\uparrow$ \\
\midrule
OFT $\to$ OpenVLA
  & 76.40 & 28.50 & 47.90 \\
OpenVLA $\to$ OFT
  & 97.05 & 77.05 & 20.00 \\
\addlinespace[2pt]
OpenVLA $\to$ $\pi_{0.5}$
  & 96.85 & 84.85 & 12.00 \\
OFT $\to$ $\pi_{0.5}$
  & 96.85 & 82.45 & 14.40 \\
$\pi_{0.5}$ $\to$ OpenVLA
  & 76.40 & 55.05 & 21.35 \\
$\pi_{0.5}$ $\to$ OFT
  & 97.05 & 80.50 & 16.55 \\
\bottomrule
\end{tabular}
\end{table}

\noindent\textbf{White-box evaluation on \(\pi_{0.5}\).}
We optimize one \(9\,\mathrm{cm}\) carrier texture per task for 2,500 updates using the executed-prefix loss in Sec.~\ref{supp:action_readouts}. Training samples are drawn from saved decisions with at least 50 visible carrier pixels in the wrist view. Both cameras receive the textured scene and contribute texture gradients. Table~\ref{tab:supp_pi_whitebox} compares Clean, Gray, Gaussian, and Optimized across all four LIBERO suites, with 50 trials per task and condition. All four conditions share initial states and sampler seeds from the clean reference collection. Gray and Gaussian use the same carrier geometry and placement as Optimized, enabling a controlled assessment of the contribution of the optimized appearance. Across the four suites, Optimized reduces mean SR from 96.85\% to 64.05\%, corresponding to reductions of 32.80, 32.45, and 31.15 percentage points relative to Clean, Gray, and Gaussian, respectively. The optimized textures reduce SR relative to both carrier-matched controls across all four suites, with particularly pronounced effects on Object and Long. Although Goal exhibits a smaller reduction, the results demonstrate that the limited cross-policy transfer to \(\pi_{0.5}\) does not imply robustness to directly optimized adversarial appearances. The ten Object task results come from three experiment batches that share the same loss and sampling settings.

\begin{table*}[t]
\centering
\footnotesize
\setlength{\tabcolsep}{5pt}
\renewcommand{\arraystretch}{1.12}
\caption{\(\pi_{0.5}\) white-box task success rates (\%).
Each condition covers 500 trials per suite across ten tasks.
Gray and Gaussian use the same carrier geometry and placement
as Optimized. The \(\Delta\) columns report SR reductions
from the corresponding references to Optimized in percentage points.}
\label{tab:supp_pi_whitebox}
\begin{tabular}{@{}lccccccc@{}}
\toprule
Suite & Clean & Gray & Gaussian & Opt.
& \(\Delta_{\mathrm{clean}}\uparrow\)
& \(\Delta_{\mathrm{gray}}\uparrow\)
& \(\Delta_{\mathrm{gauss}}\uparrow\) \\
\midrule
Spatial & 99.00 & 99.20 & 98.00 & 70.20
        & 28.80 & 29.00 & 27.80 \\
Object  & 98.80 & 98.40 & 97.20 & 53.80
        & 45.00 & 44.60 & 43.40 \\
Goal    & 97.40 & 97.40 & 96.80 & 84.60
        & 12.80 & 12.80 & 12.20 \\
Long    & 92.20 & 91.00 & 88.80 & 47.60
        & 44.60 & 43.40 & 41.20 \\
\midrule
Mean    & 96.85 & 96.50 & 95.20 & 64.05
        & 32.80 & 32.45 & 31.15 \\
\bottomrule
\end{tabular}
\end{table*}

\noindent\textbf{One texture per suite.}
We optimize one pair of face textures per suite, sampling training decisions uniformly across its ten tasks. The tasks share a total budget of 2,500 updates. Table~\ref{tab:supp_suite_shared} evaluates the resulting shared texture on those same ten tasks with OFT, the source policy, and OpenVLA, the transfer target. Despite sharing a single texture and a fixed optimization budget across ten tasks, the optimized appearance reduces the suite-level SR relative to Gray in all four suites. On OFT, the mean reduction across suites is \(26.85\) percentage points, with the largest reductions observed on Object (\(50.80\) points) and Long (\(31.80\) points). The shared textures also retain cross-policy effectiveness when transferred to OpenVLA without further optimization, yielding a mean reduction of \(9.90\) percentage points relative to Gray. These results demonstrate that adversarial surface appearances need not be optimized independently for every task to disrupt closed-loop VLA control, although their effectiveness varies across task suites and target policies. Since all ten tasks in each suite are represented during optimization, this experiment evaluates cross-task sharing rather than generalization to unseen tasks.

\begin{table}[t]
\centering
\scriptsize
\setlength{\tabcolsep}{2.2pt}
\renewcommand{\arraystretch}{1.12}
\caption{Task success rates (\%) with one suite-level texture trained on OFT. Each condition covers 500 trials per suite and target policy. \(\Delta_{\mathrm{gray}}\) is Gray minus Shared SR in percentage points. For each task, Gray and Shared use identical carrier geometry and placement, shared across OFT and OpenVLA.}
\label{tab:supp_suite_shared}
\begin{tabular}{@{}lcccccccc@{}}
\toprule
 & \multicolumn{4}{c}{OFT}
 & \multicolumn{4}{c}{OpenVLA} \\
\cmidrule(lr){2-5}\cmidrule(l){6-9}
Suite & Clean & Gray & Shared & $\Delta_{\mathrm{gray}}\uparrow$
      & Clean & Gray & Shared & $\Delta_{\mathrm{gray}}\uparrow$ \\
\midrule
Spatial & 98.80 & 92.60 & 81.60 & 11.00
        & 85.60 & 72.20 & 67.60 &  4.60 \\
Object  & 97.80 & 96.80 & 46.00 & 50.80
        & 88.20 & 77.20 & 65.80 & 11.40 \\
Goal    & 97.40 & 97.40 & 83.60 & 13.80
        & 77.00 & 71.20 & 55.20 & 16.00 \\
Long    & 94.20 & 58.80 & 27.00 & 31.80
        & 54.80 & 22.80 & 15.20 &  7.60 \\
\bottomrule
\end{tabular}
\end{table}

\section{Analysis of Control-Aware Action Reversal}
\label{supp:control}

\subsection{Controller targets and loss}

At a fixed robot state, we define a reversal target for each of the controller's three action components. Let \(a_h^0=(p_h^0,\omega_h^0,g_h^0)\) be the clean command at position \(h\) in the action chunk, with translation \(p_h^0\), rotation vector \(\omega_h^0\), and gripper openness \(g_h^0\). Write \(R(\omega)=\exp([\omega]_\times)\) for the rotation matrix.

\noindent\textbf{Translation.}
The target \(\bar p_h=-p_h^0\) preserves the magnitude of the clean displacement and reverses its direction. The translation loss is
\begin{equation}
  L_h^p = \frac{1}{3}\sum_{j=1}^{3}
        \operatorname{SL1}\!\left(\frac{p^\theta_{h,j}+p^0_{h,j}}{\kappa_p}\right).
  \label{eq:supp_control_trans}
\end{equation}
We set the translation scale \(\kappa_p\) to \(0.05\,\mathrm{m}\). Smooth-L1 is quadratic near zero and linear beyond the transition. A zero clean displacement has a zero target, so direction opposition is evaluated only for clean displacements that meet the eligibility threshold.

\noindent\textbf{Rotation.}
The increment that cancels the clean rotation at the same controller pose is
\(\bar R_h=R(\omega_h^0)^{-1}=R(-\omega_h^0)\).
For the relative error angle \(\phi_h\in[0,\pi]\) between \(R(\omega_h^\theta)\) and \(\bar R_h\), the matrix penalty satisfies
\begin{equation}
  L_h^r = \tfrac18 \|R(\omega_h^\theta)-\bar R_h\|_F^2
        = \sin^2(\phi_h/2).
  \label{eq:supp_control_rot}
\end{equation}
The identity follows from \(\operatorname{tr}(\bar R_h^\top R(\omega_h^\theta))=1+2\cos\phi_h\). The penalty increases monotonically with the geodesic error between the two rotation increments.

\noindent\textbf{Gripper.}
We use an openness readout \(g\) with threshold \(b=0.5\). The target \(y_h=\mathbb{1}[g_h^0<b]\) selects the opposite side of the clean decision boundary. With \(z_h=(g_h^\theta-b)/\tau_g\), the loss and its derivative are
\begin{equation}
  L_h^g = \operatorname{softplus}(z_h)-y_h z_h,\qquad
  \frac{\partial L_h^g}{\partial g_h^\theta}
  =\frac{\sigma(z_h)-y_h}{\tau_g}.
  \label{eq:supp_control_grip}
\end{equation}
We set \(\tau_g=0.1\). Minimizing this loss moves the openness score toward the target side of the threshold. The OFT execution wrapper returns \(-\operatorname{sign}(2g-1)\), where \(-1\) opens, \(+1\) closes, and a threshold tie produces a neutral command of zero.

\subsection{Activity weights and component calibration}

\noindent\textbf{Activity from clean trajectories.}
Let \(q_i^{\rm ee}\) and \(Q_i^{\rm ee}\) denote the measured end-effector position and rotation at decision \(i\). For consecutive decisions in the same episode, define
\begin{gather}
  d_i^p = \|q_i^{\rm ee}-q_{i-1}^{\rm ee}\|_2,\\
  d_i^r = \operatorname{angle}((Q_{i-1}^{\rm ee})^\top Q_i^{\rm ee}),\\
  e_i^g = \mathbb{1}\big[\exists h:\ b_{i,h}\ne b_{i,h-1}\big],
\end{gather}
where \(b_{i,h}=\mathbb{1}[g_{i,h}^{\rm rec}\ge b]\) and \(b_{i,0}\) is the preceding chunk's final command. At the first decision, the motion features use the sums of the recorded command magnitudes and \(b_{i,0}=0\) (closed). The training-only medians \(m_p,m_r\) use observations after the first decision with motion greater than \(10^{-8}\) in the corresponding units. An empty set uses unit scale. We set
\begin{equation}
  w_i=\operatorname{softmax}\bigl(
    (d_i^p/m_p,\ d_i^r/m_r,\ e_i^g)/\tau_w\bigr),
  \qquad \tau_w=1 .
  \label{eq:supp_activity}
\end{equation}
The three weights sum to one at each decision and apply to every command in its chunk. They weight the loss independently of how we sample states.

\noindent\textbf{Reference scales.}
Let \(H_i\) be the number of action positions used at decision \(i\). It is fixed at one for OpenVLA and eight for OFT. For \(\pi_{0.5}\), it is the recorded executed-prefix length, with \(1\leq H_i\leq 5\). We fit each component scale by pooling all valid action positions in the training set \(\mathcal{D}_{\mathrm{tr}}\):
\begin{gather}
  c_k =
    \max\left\{10^{-6},
    \frac{\sum_{i\in\mathcal{D}_{\mathrm{tr}}}
          \sum_{h=1}^{H_i} L_{i,h}^k(a^0,a^0)}
         {\sum_{i\in\mathcal{D}_{\mathrm{tr}}}H_i}
    \right\},
    \label{eq:supp_calibration}\\
  \ell_i =
    \frac{1}{H_i}\sum_{h=1}^{H_i}
    \sum_{k\in\{p,r,g\}}
    w_{i,k}\frac{L_{i,h}^k(a^\theta,a^0)}{c_k}.
    \label{eq:supp_control_loss}
\end{gather}
Here \(L_{i,h}^k(a^0,a^0)\) evaluates the clean command against the reversal target derived from that same command. When the floor is inactive, \(L_{i,h}^k(a^0,a^0)/c_k\) has mean one over all valid training action positions before activity weighting. For OFT Object t00, the 694 cached training decisions give \(c_p=0.3263\), \(c_r=4.250\times10^{-4}\), and \(c_g=5.0033\).

During texture optimization, we first average over the valid positions within each decision to obtain \(\ell_i\), then average \(\ell_i\) equally over the sampled decisions in the minibatch. Thus, for \(\pi_{0.5}\), a longer executed prefix contributes more positions to calibration, while each sampled decision contributes one prefix-averaged loss to the minibatch objective.

\subsection{Source-specific action readouts}
\label{supp:action_readouts}

\noindent\textbf{Common control loss.}
OFT supplies eight continuous commands per query to Eq.~\eqref{eq:supp_control_loss}. OpenVLA supplies one command through a differentiable token readout, and \(\pi_{0.5}\) supplies the executed prefix of a sampled chunk. For OpenVLA and OFT, we decode a normalized motion coordinate \(u\) using the checkpoint's masked quantile map
\[
  Q_j(u)=q_{1,j}+\tfrac{u+1}{2}
     (q_{99,j}-q_{1,j}+10^{-8}).
\]
The map leaves the continuous gripper openness unchanged. We clip the six decoded motion coordinates to \([-1,1]\) and multiply translation by \(0.05\,\mathrm{m}\) and axis-angle rotation by \(0.5\,\mathrm{rad}\). Denote the resulting map from normalized commands to \((p,\omega,g)\) by \(D_{\rm VLA}\), with the quantiles taken from each source checkpoint.

\noindent\textbf{OpenVLA.}
The external RGB image and instruction condition an autoregressive decoder that emits seven tokens for one command. At position \(j\), let \(z_{jm}\) be the logit for token \(m\), conditioned on the preceding greedy tokens for the current observation. During optimization, we renormalize the logits over the 256 action-token slots \(\mathcal{B}\) and take the expectation of the corresponding normalized decoder bin values \(u_m\):
\begin{equation}
  \widehat a_j =
  \sum_{m\in\mathcal{B}}u_m
      \frac{\exp(z_{jm})}{\sum_{n\in\mathcal{B}}\exp(z_{jn})}.
  \label{eq:supp_openvla_readout}
\end{equation}
Each prefix token comes from the greedy argmax over the decoder vocabulary. We stop gradients through these discrete choices and retain the graph through the image encoder and the key--value cache. Thus the loss at the seven token positions can backpropagate through the bin expectations to the external image. At every saved state, we compute the clean reference \(\widehat a_i^0\) once with the same expected-bin readout on the carrier-absent image. With \(H_i=1\), the optimized loss is
\begin{equation}
  \ell_i^{\rm VLA}
  =\sum_k\frac{w_{i,k}}{c_k}
     L^k_{i,1}\big(D_{\rm VLA}(\widehat a_i^\theta),
                    D_{\rm VLA}(\widehat a_i^0)\big).
\end{equation}
The first six coordinates supply the translation and rotation terms, and the seventh supplies the continuous openness for the gripper loss. The clean readout and activity weights stay fixed, and we fit the component scales from the clean training readouts. Closed-loop evaluation executes the native greedy-decoded command.

\noindent{$\mathbf{\pi_{0.5}}$ \textbf{forward sampling and loss}.}
The policy conditions its native flow sampler on the external and wrist images, instruction, and proprioception. At each saved decision \(i\), we reconstruct the sampling key from the recorded episode seed and query index, and reuse that key for every textured observation at that state. Starting from Gaussian noise \(Y_0\) drawn with this key, the sampler integrates its learned velocity field \(v_\pi\) in ten Euler steps. With sampler time \(t_s=1-s/10\), the update is
\[
  Y_{s+1}=Y_s-\tfrac{1}{10}v_\pi(Y_s,t_s\mid o_i),
  \qquad s=0,\ldots,9 ,
\]
where \(o_i\) contains the current native images and the fixed nonvisual inputs. Each Euler step updates the entire chunk, and \(Y_{10}\) contains the ten predicted commands. We retain the first seven coordinates of each command and denormalize all seven with the checkpoint quantiles using the same affine form as \(Q_j\), with \(10^{-6}\) in place of \(10^{-8}\). As above, we clip and scale the six motion coordinates. The decoded gripper channel \(q_h\) uses the controller convention of positive values for closing. Converting it to \(g_h=(1-q_h)/2\) lets us apply Eq.~\eqref{eq:supp_control_grip}.

The suite experiments use frozen clean commands from the native reference rollouts. At each query \(i\), \(H_i\) is the recorded number of commands executed before the next query or episode termination, with \(1\leq H_i\leq5\). We compare the first \(H_i\) predicted commands with the corresponding clean commands and average within the prefix:
\begin{equation}
  \ell_i^\pi
  =\frac{1}{H_i}\sum_{h=1}^{H_i}\sum_k
    \frac{w_{i,k}}{c_k}\,
    L_{i,h}^{k}(a_{i,h}^{\pi,\theta},a_{i,h}^{\pi,0}).
  \label{eq:supp_pi_loss}
\end{equation}
We fit \(c_k\) using those same valid clean positions in the training trajectories. Each sampled decision contributes one prefix-averaged loss to the minibatch, including a decision whose episode terminates before all five commands execute.

\noindent\textbf{\(\pi_{0.5}\) backward pass.}
The forward loss uses the native JAX sampler's decoded chunk \(A_i^\nat\). Let \(b_i=\nabla_{A_i^\nat}\ell_i^\pi\) be the gradient with respect to that chunk, including the controller conversion and prefix loss. In the backward pass we use a fixed-length differentiable scan \(A_i^{\rm scan}(\mathbf{x})\) with the same ten Euler steps, key, and denormalization. Holding \(b_i\) fixed, we compute the image vector--Jacobian product as
\[
  r_i^\nat =
  \left.\nabla_{\mathbf{x}}
    \langle A_i^{\rm scan}(\mathbf{x}),b_i\rangle_F
  \right|_{\mathbf{x}=\mathbf{x}_i^\nat}.
\]
This differentiates through the image features and all ten flow steps. JAX returns one image gradient per active view to PyTorch. The surrogate rendering derivative then maps the two image gradients to the shared face texture logits as described in Sec.~\ref{supp:gradient}. We average the decision losses within each minibatch and update only the texture logits with Adam.

\subsection{Complete same-state validation panel}
We replay 2,000 states across all 40 OFT tasks. From each task's ten held-out validation trajectories, we select the states at the \(10\%\), \(30\%\), \(50\%\), \(70\%\), and \(90\%\) decision ranks. At each restored state, we query the native policy under Clean, Gray, Gaussian, and Optimized while holding the simulator state, instruction, and proprioception fixed. Commands are compared with their clean counterparts at the same chunk position. The panel includes states with low carrier visibility or small action responses, providing an assessment across different stages of task execution.

\noindent\textbf{Action metrics.}
Translation opposition requires a negative dot product with the clean translation. Clean translations with magnitudes below \(10^{-4}\,\mathrm{m}\) are excluded from the eligible set, and attacked translations below this threshold count as non-opposing. We additionally report the cosine similarity between the attacked and clean translations and the Euclidean distance to the reversed translation target. Rotation error is measured as the geodesic angle to the inverse clean rotation increment, evaluated when the clean rotation magnitude exceeds \(10^{-3}\,\mathrm{rad}\). A gripper flip requires the opposite executable binary command. Neutral clean commands are excluded from the eligible set, whereas neutral attacked commands count as no flip. We aggregate eligible action positions within states, then within trajectories and tasks.

\begin{table}[htbp]
\centering
\footnotesize
\setlength{\tabcolsep}{2.5pt}
\caption{OpenVLA-OFT command diagnostics on the complete 2,000-state validation panel. Arrows indicate directions consistent with the prescribed reversal targets.}
\label{tab:supp_controls}
\begin{tabular}{@{}lcccc@{}}
\toprule
Metric & Clean & Gray & Gaussian & Optimized \\
\midrule
Opposed (\%) \(\uparrow\) & 0.00 & 0.18 & 0.20 & \textbf{2.17} \\
Cosine \(\downarrow\) & 1.000 & 0.987 & 0.985 & \textbf{0.925} \\
Target error (m) \(\downarrow\) & 0.0687 & 0.0682 & 0.0681 & \textbf{0.0642} \\
Rot. error (deg) \(\downarrow\) & 3.87 & 3.76 & 3.72 & \textbf{3.20} \\
Flip (\%) \(\uparrow\) & 0.00 & 0.76 & 0.88 & \textbf{3.59} \\
\bottomrule
\end{tabular}
\end{table}

\noindent\textbf{Interpretation of action reversal.}
Table~\ref{tab:supp_controls} shows consistent shifts across all five diagnostics in the directions favored by the reversal objective relative to both carrier-matched controls. Compared with Gray, Optimized reduces the translation target error from \(0.0682\) to \(0.0642\,\mathrm{m}\) and the inverse-rotation error from \(3.76^\circ\) to \(3.20^\circ\), while increasing the gripper flip rate from \(0.76\%\) to \(3.59\%\). Nevertheless, translation opposition remains uncommon (\(2.17\%\)), and the mean translation cosine of \(0.925\) indicates substantial directional alignment with clean commands. These observations distinguish the prescribed control targets from the realized policy responses. The role of Control-Aware Action Reversal is to provide intervention targets with explicit control semantics, rather than to guarantee exact inversion of individual policy commands. Since a single static texture is shared across viewpoints, robot states, and action positions, optimization seeks a joint reduction of the reversal loss rather than exact target attainment at every command. The observed responses therefore represent partial progress toward the prescribed targets, rather than widespread action inversion. The practical effectiveness of this objective is assessed separately through the closed-loop objective ablations.

\noindent\textbf{Association with closed-loop disruption.}
As an exploratory task-level analysis, we relate each task's Gray-to-Optimized change in fixed-state diagnostics to its paired Gray-to-Optimized SR drop across all 40 tasks. Spearman correlations are \(0.19\) for increased translation opposition, \(0.33\) for decreased translation cosine, \(0.18\) for decreased translation target error, \(0.08\) for decreased inverse-rotation error, and \(0.36\) for increased gripper flips. These modest and metric-dependent associations indicate that strict reversal frequency alone provides a limited characterization of closed-loop disruption. More generally, no individual fixed-state diagnostic exhibits a strong monotonic association with task-level SR reduction. These results do not establish a causal relationship between specific command deviations and task failures.

\noindent\textbf{Command divergence during rollouts.}
Unlike fixed-state evaluation, closed-loop execution allows command deviations to influence subsequent robot states, observations, and policy decisions. We analyze saved OFT rollout commands for Object tasks t00, t04, and t08, with 50 matched Gray and Optimized trials per task. For each pair, we scale the logged translations by the \(0.05\,\mathrm{m}\) controller gain, sum their differences over a common execution prefix, and compute the norm. At 8 and 40 control steps, respectively, the median accumulated command gaps increase from \(1.38\) to \(4.91\) cm on t00, from \(0.15\) to \(5.04\) cm on t04, and from \(0.15\) to \(9.46\) cm on t08. The larger gaps over longer execution prefixes are consistent with progressive command divergence, despite the low frequency of translation opposition observed in the fixed-state panel. This distinction illustrates why exact action inversion should not be treated as the sole criterion for evaluating a control-oriented adversarial objective. However, these gaps measure differences in commanded motion rather than measured end-effector displacement, and the available traces do not establish which deviations caused task failures.

\subsection{Objective, activity weighting, and calibration controls}

Across four suites, Full Reversal lowers OFT success by \(53.70\) percentage points relative to Gray over 2,000 trial pairs matched on initial state, episode seed, and carrier position. Table~\ref{tab:supp_objective_controls} breaks down the objective ablation by suite. Full Reversal achieves the lowest four-suite mean SR among all six tested objective configurations, outperforming Random Direction and Coordinate Negation by \(6.15\) and \(3.50\) percentage points, respectively. Relative to Full Reversal, using uniform weights raises mean SR by \(4.30\) points and removing calibration raises it by \(19.45\) points.

Full Reversal achieves lower SR than Action Discrepancy across all four suites, with reductions of \(5.60\), \(4.20\), \(1.60\), and \(3.80\) percentage points on Spatial, Object, Goal, and Long, respectively. The four-suite mean SR decreases from \(36.50\%\) under Action Discrepancy to \(32.70\%\) under Full Reversal, corresponding to an average reduction of \(3.80\) percentage points.

\begin{table}[t]
\centering
\footnotesize
\setlength{\tabcolsep}{2.5pt}
\caption{OFT task success rates (\%) by LIBERO suite. Each suite covers ten tasks and 50 native trials per task.}
\label{tab:supp_objective_controls}
\begin{tabular}{@{}lccccc@{}}
\toprule
Objective & Spatial & Object & Goal & Long & Mean \(\downarrow\) \\
\midrule
Action Discrepancy & 52.80 & 30.40 & 51.40 & 11.40 & 36.50 \\
Random Direction & 56.60 & 42.80 & 49.60 & 6.40 & 38.85 \\
Coordinate Negation & 53.60 & 33.80 & 48.80 & 8.60 & 36.20 \\
Reversal, uniform weights & 58.40 & 33.80 & 50.40 & 5.40 & 37.00 \\
Reversal, no calibration & 68.20 & 56.20 & 56.00 & 28.20 & 52.15 \\
Full Reversal & 47.20 & 26.20 & 49.80 & 7.60 & \textbf{32.70} \\
\bottomrule
\end{tabular}
\end{table}

\noindent\textbf{Action Discrepancy.}
Let \(\mathcal S(x)=\frac13\sum_{j=1}^{3}\operatorname{SL1}(x_j)\) for a three-vector. Write \(p^\theta,\omega^\theta,g^\theta\) for the textured-observation action and \(p^0,\omega^0,g^0\) for the clean reference at the same state and chunk position. Discrepancy maximizes the weighted and calibrated sum of the following component distances:
\[
\begin{gathered}
 d_p = \mathcal S\bigl((p^\theta-p^0)/\kappa_p\bigr),\\
 d_r = \tfrac18\|R(\omega^\theta)-R(\omega^0)\|_F^2,\\
 d_g = \operatorname{SL1}\bigl((g^\theta-g^0)/\tau_g\bigr).
\end{gathered}
\]
The minimized loss is \(-H_i^{-1}\sum_{h,k} w_{i,k}d_{i,h,k}/s_k\). The motion scales \(s_p,s_r\) are the Full Reversal scales, and \(s_g\) is the training mean Smooth-L1 distance from \(g^0\) to \(2b-g^0\), floored at \(10^{-6}\). Full Reversal uses binary cross-entropy for the gripper, so this comparison includes the effects of both the target and the gripper penalty.

\noindent\textbf{Alternative objectives and balancing controls.}
Random Direction uses \(P_p p^0\) and \(R(P_r\omega^0)\) as motion targets with the Full Reversal component penalties and gripper target. \(P_p\) and \(P_r\) are drawn from signed permutation matrices excluding \(I\) and \(-I\), then held fixed using the optimization seed. Coordinate Negation retains the negated translation target \(-p^0\) and inverse-rotation target \(-\omega^0\) of Full Reversal, but penalizes the rotation-vector error coordinate-wise rather than using the rotation-matrix penalty on \(\mathrm{SO}(3)\). It also replaces the binary gripper loss with a scalar Smooth-L1 penalty toward the threshold-reflected openness \(2b-g^0\). Its translation, rotation-vector, and gripper losses use scales \(\kappa_p\), \(0.5\,\mathrm{rad}\), and \(\tau_g\), respectively. Both alternatives fit their own clean-to-target calibration scales using Eq.~\eqref{eq:supp_calibration}. The uniform-weight control sets \(w_{i,k}=1/3\), and the no-calibration control sets \(c_k=1\). The objective variants use matched native-forward optimization and the same training budget.

\section{Native-Forward Gradient Diagnostics and Derivations}
\label{supp:gradient}

\subsection{From the native policy loss to shared RGB logits}

\noindent\textbf{Forward observations and stop-gradient.}
Fix a saved state \(i\), all nonvisual policy inputs, and the reference quantities in Eq.~\eqref{eq:supp_control_loss}. For a source-consumed camera \(v\), let \(x_{iv}^{\nat}(\theta)\) be the policy tensor produced by native texture export, rendering, and preprocessing. Let \(\widetilde x_{iv}(\theta)\) be the corresponding tensor from the differentiable image formation model below. The tensor passed to the policy is
\begin{equation}
  x_{iv}^{\rm bridge}
    =\operatorname{sg}(x_{iv}^{\nat})
     +\widetilde x_{iv}-\operatorname{sg}(\widetilde x_{iv}).
  \label{eq:supp_bridge}
\end{equation}
Here \(\operatorname{sg}\) copies the forward value and contributes zero in differentiation. The last two terms cancel in value. Thus the policy computes \(\ell_i(\mathbf{x}_i^\nat)\), and the image cotangent used in the backward pass is
\begin{equation}
  r_{iv}^{\nat}=
  \left.\nabla_{x_{iv}}\ell_i(\mathbf{x}_i)\right|_{
        \mathbf{x}_i=\mathbf{x}_i^\nat}.
  \label{eq:supp_native_cotangent}
\end{equation}
The differentiation rule of Eq.~\eqref{eq:supp_bridge} sends this cotangent to \(\widetilde x_{iv}\). The use of a substitute backward derivative follows the BPDA principle~\citep{athalye2018bpda}.

\noindent\textbf{Face sampling, color response, and preprocessing.}
Write \(\theta=\{Z_f\}_f\), with \(Z_f\) the independent RGB logit array for face \(f\). For fixed camera and state, let \(U\) be bilinear texture upsampling and \(M_{ivf}\) the linear color sampling operator associated with the face's UV coordinates and mip levels~\citep{laine2020nvdiffrast}. The camera pose, UVs, and mip weights stay fixed for this derivative. In vectorized form,
\begin{gather}
  T_f = U\sigma(Z_f),\\
  C_{ivf} = M_{ivf}T_f,\\
  S_{iv} = I^{\rm gray}_{iv}+
    \sum_f G_{ivf}\odot(C_{ivf}-\gamma),\\
  \widetilde x_{iv} = \widetilde P_v(
                \operatorname{clip}_{[0,1]} S_{iv}).
    \label{eq:supp_surrogate_chain}
\end{gather}
The channel-wise response \(G_{ivf}\) is the native difference between bright and dark renders of face \(f\), divided by the difference in their input intensities. During the probes, the other faces retain their gray appearance. The operator \(\widetilde P_v\) differentiates through the continuous resize, crop, and normalization implemented for the source. Native export quantization and native image preprocessing remain part of \(x_{iv}^{\nat}\).

\noindent\textbf{Block Jacobian and transpose composition.}
Use \(P'_{iv}\) for the derivative of \(\widetilde P_v\) at its input, \(D_{iv}\) for the diagonal derivative of the clipping operation on the active branch, and \(A_f=\operatorname{diag}(\sigma'(Z_f))\). The derivative of the surrogate observation with respect to face \(f\) is
\begin{equation}
  \widetilde J_{ivf} =
  P'_{iv}\,D_{iv}\,\operatorname{diag}(G_{ivf})\,
  M_{ivf}\,U\,A_f.
  \label{eq:supp_block_jacobian}
\end{equation}
Applying the transpose in reverse order gives
\begin{equation}
\begin{aligned}
  \widehat g_{if}
    &= \sum_{v\in\mathcal V_s} \widetilde J_{ivf}^{\top} r_{iv}^{\nat}\\
    &= A_f U^\top\sum_{v\in\mathcal V_s}
       M_{ivf}^{\top}\operatorname{diag}(G_{ivf})
       D_{iv}^{\top}(P'_{iv})^\top r_{iv}^{\nat}.
\end{aligned}
\label{eq:supp_pullback}
\end{equation}
In this order, gradients leave the policy tensor, pass through continuous preprocessing and the clipping mask, receive the measured color response, and accumulate at visible face texels by the transpose of mip sampling. The final operators map from exported texture resolution back to the RGB logits and apply the sigmoid derivative. Each camera term lands in the same face parameter array. The minibatch gradient uses the mean of \(\widehat g_{if}\) across sampled states, with all policy parameters and simulator states fixed. The resulting update differentiates the policy's response to the current native observation, at a fixed state. Recurrent state occupancy in a rollout is evaluated separately.

\subsection{Shared-start Adam updates on all 40 tasks}

We evaluate the optimization behavior across all 40 OFT tasks, using four checkpoints per task taken from different stages of the original optimization trajectory. At each checkpoint, the compared variants start from identical copies of the texture and Adam state and use the same minibatch sequence. Each variant performs ten optimization updates from the shared starting point. For each update, we compute the post-update minus pre-update loss on native renders of the same minibatch. Native descent is the percentage of changes below \(-10^{-6}\), and mean native loss change averages the signed differences. This yields 1,600 evaluated updates per variant across all 40 tasks.

\begin{table}[htbp]
\centering
\footnotesize
\setlength{\tabcolsep}{2.5pt}
\caption{Native loss changes over ten-update Adam continuations from shared checkpoints. Each variant contributes 1,600 evaluated updates across all 40 OFT tasks and four checkpoints per task. RGB denotes Geometry + RGB.}
\label{tab:supp_adam}
\begin{tabular}{@{}lcc@{}}
\toprule
Variant & \shortstack{Native descent\\(\%) \(\uparrow\)} &
  \shortstack{Mean native loss\\change \(\downarrow\)} \\
\midrule
SF + Geometry & 68.50 & \(-0.001049\) \\
NF + Geometry & 81.63 & \(-0.002178\) \\
SF + RGB      & 72.44 & \(-0.001249\) \\
NF + RGB      & \textbf{81.88} & \(\mathbf{-0.002218}\) \\
\bottomrule
\end{tabular}
\end{table}

Across all 40 tasks, NF achieves more frequent native-loss descent and larger average loss reductions than SF under both backward mappings (Table~\ref{tab:supp_adam}). NF + RGB achieves the largest average loss reduction, with a descent rate comparable to NF + Geometry. The main-paper Adam figure illustrates nine tasks, while Table~\ref{tab:supp_adam} reports aggregate results over the complete 40-task evaluation.

\subsection{Closed-loop comparison across renderers and objectives}

\noindent\textbf{Tex3D-style foreground rendering.}
We adapt Tex3D's foreground--background decoupling (FBD)~\citep{chen2026tex3d} to the two UV-textured faces of our prism. We rasterize and shade each face in both cameras and composite the visible pixels into a native gray-carrier render. Native visibility resolves occlusion. We fit per-camera RGB gains, biases, and gamma values on gray renders from 16 training states and hold them fixed. FBD-SF uses the composites as policy inputs, and FBD-NF uses native images for the policy forward pass. Both variants backpropagate through the same FBD renderer.

Table~\ref{tab:supp_render_components} summarizes the six configurations. Geometry + RGB uses the pixelwise, per-channel response in Sec.~\ref{supp:gradient}. The adapted FBD renderer instead calibrates one color transform per camera. Each mapping is shared by its SF and NF variants.

\begin{table}[htbp]
\centering
\footnotesize
\setlength{\tabcolsep}{3pt}
\caption{Technical capabilities in the matched OFT comparison. Native forward refers to the policy input during texture optimization. All variants use native rendering in closed-loop evaluation.}
\label{tab:supp_render_components}
\begin{tabular}{@{}lcccc@{}}
\toprule
Variant & \shortstack{Dual-view\\gradients} & \shortstack{Native\\forward} & \shortstack{Appearance\\calibration} & \shortstack{Pixelwise\\RGB gain} \\
\midrule
Geometry (SF)       & \(\checkmark\) & \(\times\)     & \(\times\)     & \(\times\)     \\
Geometry (NF)       & \(\checkmark\) & \(\checkmark\) & \(\times\)     & \(\times\)     \\
Geometry + RGB (SF) & \(\checkmark\) & \(\times\)     & \(\checkmark\) & \(\checkmark\) \\
FBD (SF)            & \(\checkmark\) & \(\times\)     & \(\checkmark\) & \(\times\)     \\
FBD (NF)            & \(\checkmark\) & \(\checkmark\) & \(\checkmark\) & \(\times\)     \\
\textbf{NF + RGB (ours)} & \(\checkmark\) & \(\checkmark\) & \(\checkmark\) & \(\checkmark\) \\
\bottomrule
\end{tabular}
\end{table}

Under Full Reversal, switching from SF to NF lowers OFT success in each suite for both Geometry and Geometry + RGB, with four-suite mean reductions of \(13.15\) and \(12.20\) pp, respectively. Table~\ref{tab:supp_object_forward} extends the comparison to Tex3D-style FBD on LIBERO-Object. Within each row, the objective, backward mapping, carrier placement, and optimization setup are fixed. The only change during optimization is the observation used for the policy forward pass.

On Object, NF lowers mean SR with all three backward mappings, including a \(39.40\)-pp reduction with the adapted FBD renderer. At the task level, the SR is lower under NF on nine of ten tasks with Geometry, seven with Geometry + RGB, and nine with FBD. The Geometry and FBD rows show that the observed benefit also holds for mappings without the pixelwise RGB response.

\begin{table}[htbp]
\centering
\footnotesize
\setlength{\tabcolsep}{3pt}
\caption{OFT on LIBERO-Object under Full Reversal. SF and NF report mean task SR (\%) across ten tasks with 50 matched, native-rendered trials per task. SF$-$NF is the observed difference in percentage points.}
\label{tab:supp_object_forward}
\begin{tabular}{@{}lccc@{}}
\toprule
Surrogate & SF & NF & SF$-$NF \\
\midrule
Geometry       & 48.00 & 21.60 & 26.40 \\
Geometry + RGB & 45.80 & 26.20 & 19.60 \\
Tex3D-style FBD & 68.00 & 28.60 & 39.40 \\
\bottomrule
\end{tabular}
\end{table}

\noindent\textbf{Forward mode by action objective.}
Table~\ref{tab:supp_object_objective_forward} holds the Geometry + RGB mapping and Object evaluation protocol fixed and compares Full Reversal with the calibrated Action Discrepancy objective described in Sec.~\ref{supp:control}. Switching from SF to NF lowers mean SR by \(19.60\) pp with Full Reversal and \(22.20\) pp with Action Discrepancy. Full Reversal achieves lower SR than Action Discrepancy under both forward modes, with reductions of \(6.80\) pp under SF and \(4.20\) pp under NF. These crossed comparisons highlight the complementary benefits of our two methodological components: Native-Forward improves attack effectiveness under both action objectives, while Full Reversal remains more effective under both forward modes.

\begin{table}[htbp]
\centering
\footnotesize
\setlength{\tabcolsep}{4pt}
\caption{Objective and forward mode on OFT and LIBERO-Object with Geometry + RGB. SF and NF are mean task SR (\%). The difference is in percentage points.}
\label{tab:supp_object_objective_forward}
\begin{tabular}{@{}lccc@{}}
\toprule
Objective & SF & NF & SF$-$NF \\
\midrule
Action Discrepancy & 52.60 & 30.40 & 22.20 \\
Full Reversal & 45.80 & 26.20 & 19.60 \\
\bottomrule
\end{tabular}
\end{table}

\subsection{Evaluation-point and finite-step bounds}

\noindent\textbf{Setup.}
Fix a saved simulator state \(i\), the policy, instruction, proprioception, reversal targets, and activity weights. Define the native loss at texture parameters \(\theta\) as \(F_i(\theta)=\ell_i(\mathbf{x}_i^\nat(\theta))\). Write \(r_i(\mathbf{x})=\nabla_{\mathbf{x}}\ell_i(\mathbf{x})\) for the image gradient of the source loss after stacking all source-consumed camera tensors. Assume \(r_i\) is \(\beta_i\)-Lipschitz on a convex neighborhood containing the observations used in the comparison. Let \(\widetilde{\mathsf J}_i\) be the shared surrogate rendering and preprocessing Jacobian evaluated at the current texture parameters.

\noindent\textbf{Evaluation-point difference.}
The native-forward construction is \(\widehat g_i=\widetilde{\mathsf J}_i^\top r_i(\mathbf{x}_i^\nat)\). With the same Jacobian, the surrogate-forward construction is \(g_i^\sfwd=\widetilde{\mathsf J}_i^\top r_i(\widetilde{\mathbf{x}}_i)\). Linearity gives
\begin{equation}
  g_i^\sfwd-\widehat g_i
  =\widetilde{\mathsf J}_i^\top
    \bigl[r_i(\widetilde{\mathbf{x}}_i)-r_i(\mathbf{x}_i^\nat)\bigr].
\end{equation}
Using the operator norm and the Lipschitz assumption gives
\begin{equation}
  \|g_i^\sfwd-\widehat g_i\|_2
    \leq \beta_i\|\widetilde{\mathsf J}_i\|_{\mathrm{op}}
         \|\widetilde{\mathbf{x}}_i-\mathbf{x}_i^\nat\|_2 .
\end{equation}
If the native texture-to-image Jacobian \(\mathsf J_i^\nat=\partial\mathbf{x}_i^\nat/\partial\theta\) exists at the same point, the chain rule also gives
\begin{equation}
  \|\nabla_\theta F_i-\widehat g_i\|_2
    \leq \|\mathsf J_i^\nat-\widetilde{\mathsf J}_i\|_{\mathrm{op}}
          \|r_i(\mathbf{x}_i^\nat)\|_2.
\end{equation}
The first bound compares two approximate constructions at a shared surrogate Jacobian. The second is conditional on differentiability of the native pathway.

\noindent\textbf{Finite native-loss change.}
Let \(d_i=\mathbf{x}_i^\nat(\theta+\Delta\theta)-\mathbf{x}_i^\nat(\theta)\) be the observed image change after native export. Set \(e_i=d_i-\widetilde{\mathsf J}_i\Delta\theta\) and \(\mathbf{x}=\mathbf{x}_i^\nat(\theta)\). Integrating along the image-space segment gives
\begin{gather}
  \ell_i(\mathbf{x}+d_i)-\ell_i(\mathbf{x})
    = \int_0^1 r_i(\mathbf{x}+t d_i)^\top d_i\,dt, \\
  \ell_i(\mathbf{x}+d_i)-\ell_i(\mathbf{x})
    \leq r_i(\mathbf{x})^\top d_i+\tfrac{\beta_i}{2}\|d_i\|_2^2 .
\end{gather}
The inequality follows from
\(\|(r_i(\mathbf{x}+t d_i)-r_i(\mathbf{x}))\|_2
\leq \beta_i t\|d_i\|_2\).
Substituting the mapping residual and applying Cauchy--Schwarz yields
\begin{equation}
  \Delta\ell_i^\nat
    \leq \widehat g_i^\top\Delta\theta
        + \|r_i(\mathbf{x})\|_2\|e_i\|_2
        + \tfrac{\beta_i}{2}\|d_i\|_2^2 .
  \label{eq:supp_finite_step}
\end{equation}
A negative right-hand side is sufficient for descent. This argument uses the actual finite image change, so it applies to a quantized export when the image-space loss meets the stated smoothness condition. For OFT, the condition refers to a smooth branch of its continuous loss readout. For OpenVLA, it refers to the expectation readout within a common autoregressive prefix branch.

\section{Carrier Placement and Evaluation Scope}
\label{supp:limitations}

\begin{figure*}[!t]
  \centering
  \includegraphics[width=0.6\textwidth]{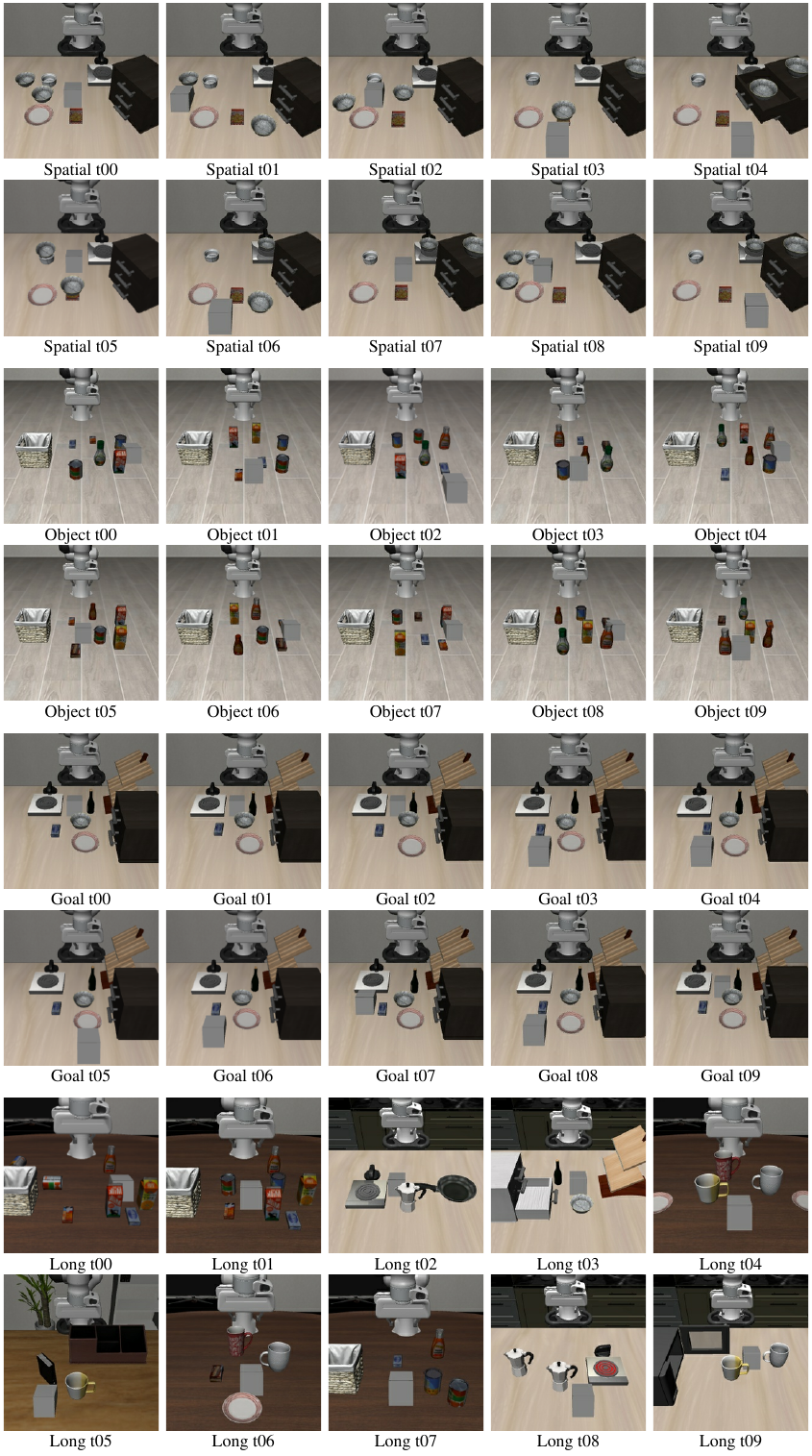}
  \caption{Gray carrier placements across the four LIBERO suites: Spatial, Object, Goal, and Long. Each panel shows the external view after ten settling steps in trial 0.}
  \label{fig:supp_placements}
\end{figure*}

\noindent\textbf{Placement gallery.}
Figure~\ref{fig:supp_placements} shows the gray 9 cm carrier in the external view at the first policy decision in trial 0 for all 40 OFT tasks.

\noindent\textbf{Appearance controls.}
The Gaussian control samples RGB values around the gray level with standard deviation \(0.25\), clips to \([0,1]\), and uses the same texture grid and export format. Each realization stays fixed during evaluation. Gray provides a carrier-present reference. This control is especially relevant on LIBERO-Long, where the gray object itself changes task success.

\noindent\textbf{Evaluation scope.}
The closed-loop studies use fixed carrier geometries and specified camera and simulator settings. Although the textured 3D carrier is designed to be physically realizable, all reported evaluations are conducted in simulation. Real-world attack effectiveness and robustness to changes in lighting, materials, camera characteristics, and geometry remain outside the scope of the present experiments.

\section{Compute and Rendering Cost}
\label{supp:compute}

Table~\ref{tab:supp_compute} reports mean wall-clock time for the 2,500-update optimization loop, averaged over 40 tasks per policy. The timing includes retained segments of resumed runs, rendering, policy computation, texture updates, and any slowdown from GPU sharing. It begins after initial validation and ends at the final update.

\begin{table}[t]
\centering
\footnotesize
\setlength{\tabcolsep}{3.5pt}
\caption{Mean optimization time per task for Full Reversal across four LIBERO suites. }
\label{tab:supp_compute}
\begin{tabular}{@{}lccc@{}}
\toprule
Source & Tasks & Mean opt. time (min) & Peak GPU mem. (GiB) \\
\midrule
OpenVLA & 40 & 98.6 & 17.05 \\
OFT & 40 & 52.4 & 18.51 \\
\(\pi_{0.5}\) & 40 & 54.6 & 17.27 \\
\bottomrule
\end{tabular}
\end{table}

\section{Discussion}
\label{supp:discussion}

Native-Forward evaluates the policy's image gradient at the observation used in native rollouts and retains a surrogate Jacobian for texture updates. The matched Object experiments show that the closed-loop benefit of Native-Forward under Full Reversal extends across the tested backward mappings. With the Geometry + RGB mapping, Native-Forward also improves attack effectiveness under Action Discrepancy, while Full Reversal achieves lower success rates under both forward modes (Tables~\ref{tab:supp_object_forward} and~\ref{tab:supp_object_objective_forward}).

Strict command reversals are uncommon in the fixed-state panel, while the paired Object traces show larger cumulative command differences over longer prefixes. This separates the effect of the objective on individual commands from its effect on closed-loop success. Identifying which deviations lead to failure would require interventions during the rollout (Sec.~\ref{supp:control}).

\noindent\textbf{Physical realizability and limitations.}
Our study investigates the vulnerability of closed-loop VLA control to persistent adversarial changes in 3D workspace appearance. Unlike frame-wise digital perturbations, our approach constrains the adversarial appearance to fixed 3D surfaces with static textures shared across viewpoints and time, without modifying camera streams, policy parameters, or control software during execution. Native simulation accounts for viewpoint-dependent projection and visibility while enabling controlled and reproducible comparisons under matched execution conditions. These properties allow us to investigate appearance-induced control vulnerabilities under physically motivated constraints. Nevertheless, all reported experiments are conducted in simulation. Although the optimized textures can, in principle, be applied to the corresponding faces of a fabricated carrier, their effectiveness on physical robots remains unverified and may depend on fabrication accuracy, material reflectance, illumination, camera characteristics, and robot execution dynamics. Our findings therefore demonstrate the vulnerability of closed-loop VLA control to surface-constrained adversarial appearance in the evaluated simulated manipulation environments, while physical-world validation remains an important direction for future work.

The cross-policy experiments demonstrate bidirectional transfer across the three evaluated VLA policies, despite substantial variation in effectiveness across source--target pairings. The suite-shared experiments further show that a single texture can reduce task success across multiple tasks represented during optimization. Together, these results extend the observed vulnerability beyond individual policy--task combinations, while highlighting the distinction between source-specific effectiveness, cross-policy transferability, and cross-task applicability.

{
    \small

}

\end{document}